\pdfoutput=1
\documentclass[10pt, logo, onecolumn, copyright]{nv}
\usepackage{graphicx}
\definecolor{nvidiagreen}{HTML}{76B900}
\definecolor{nvgreen}{HTML}{D3E9AD}
\definecolor{revblue}{HTML}{222222}

\definecolor{revpurple}{HTML}{222222}
\newcommand{\revtwo}[1]{#1}
\newenvironment{revtwoblock}{}{}
\definecolor{eqQuery}{HTML}{F3D58D}
\definecolor{eqPool}{HTML}{B5B0F5}
\definecolor{eqKey}{HTML}{8EBDEC}
\definecolor{eqCoarse}{HTML}{EC9124}
\definecolor{eqRes}{HTML}{6EB00A}
\newcommand{\hlMathBox}[2]{\mathchoice%
  {{\begingroup\setlength{\fboxsep}{0.55pt}\colorbox{#1}{\(\displaystyle\color{black}\vphantom{\tilde{\boldsymbol{S}}_{ij}}#2\)}\endgroup}}%
  {{\begingroup\setlength{\fboxsep}{0.45pt}\colorbox{#1}{\(\textstyle\color{black}\vphantom{\tilde{\boldsymbol{S}}_{ij}}#2\)}\endgroup}}%
  {{\begingroup\setlength{\fboxsep}{0.25pt}\colorbox{#1}{\(\scriptstyle\color{black}\vphantom{\tilde{\boldsymbol{S}}_{ij}}#2\)}\endgroup}}%
  {{\begingroup\setlength{\fboxsep}{0.2pt}\colorbox{#1}{\(\scriptscriptstyle\color{black}\vphantom{\tilde{\boldsymbol{S}}_{ij}}#2\)}\endgroup}}%
}

\newcommand{\hlC}[1]{\hlMathBox{eqCoarse!36}{#1}}
\newcommand{\hlR}[1]{\hlMathBox{eqRes!32}{#1}}

\newsavebox{\figsqKfour}

\usepackage{mdframed}
\usepackage{color}
\usepackage{xcolor}
\usepackage[table]{xcolor}
\usepackage[utf8]{inputenc}
\usepackage[T1]{fontenc}

\usepackage{amsfonts}
\usepackage{nicefrac}
\usepackage{microtype}
\usepackage{multirow}
\usepackage{multicol}
\usepackage{tabto}
\usepackage{xspace}
\usepackage{amsmath}
\usepackage{adjustbox}
\usepackage{enumitem}
\usepackage{wrapfig}
\usepackage{dblfloatfix}
\usepackage{times}
\usepackage{inconsolata}
\usepackage{verbatim}
\usepackage{amssymb}
\usepackage{mathtools}
\usepackage{caption}
\usepackage{subcaption}
\usepackage{array}
\usepackage{colortbl}
\usepackage{booktabs}
\usepackage{bbm}
\usepackage{makecell}
\usepackage{float}
\usepackage{placeins}
\usepackage{siunitx}
\usepackage{pifont}
\usepackage{marvosym}
\usepackage{listings}
\usepackage{pdflscape}
\usepackage{footmisc}
\usepackage{url}
\usepackage{tabularx}
\usepackage{hhline}
\usepackage{diagbox}
\usepackage{tcolorbox}
\usepackage[nameinlink]{cleveref}
\usepackage{hyperref}
\usepackage[square,sort,comma,numbers]{natbib}
\usepackage{fp}
\usepackage{authblk}
\usepackage{xspace}

\usepackage{tikz}
\usetikzlibrary{calc,arrows.meta,positioning,decorations.pathreplacing}

\crefname{section}{Sec.}{Sec.}
\crefname{equation}{Eq.}{Eqs.}
\crefname{figure}{Figure}{Figures}
\crefname{table}{Table}{Tables}
\Crefname{figure}{Figure}{Figures}
\Crefname{table}{Table}{Tables}
\newcommand{\xmarker}{\ding{55}}
\newcommand{\cmarker}{\ding{51}}

\newcommand{\ourmethod}{Sol-Attn2}

\newcommand{\todo}[1]{}

\makeatletter
\newcommand{\hlrow}{\noalign{\hbox to\z@{\smash{\color{nvgreen}\vrule \@height\z@ \@depth\dimexpr\ht\@arstrutbox+\dp\@arstrutbox\relax \@width\linewidth}\hss}}}
\newsavebox{\hlbox}\newlength{\hltabw}
\newcommand{\hlrowt}{\noalign{\hbox to\z@{\smash{\color{nvgreen}\vrule \@height\z@ \@depth\dimexpr\ht\@arstrutbox+\dp\@arstrutbox\relax \@width\hltabw}\hss}}}
\makeatother
\makeatletter
\DeclareRobustCommand{\sbv}[1]{\ifcsname sbv@#1\endcsname\csname sbv@#1\endcsname\else\PackageError{sbnum}{unknown scoreboard key #1}{}\fi}
\newcommand{\sbvdef}[2]{\expandafter\gdef\csname sbv@#1\endcsname{#2}}
\makeatother
\sbvdef{pass_ms}{0.29}
\sbvdef{pass_bw_pct}{93}
\sbvdef{dense_passes}{89}
\sbvdef{kern_passes10}{10.4}
\sbvdef{kern_passes20}{15.7}
\sbvdef{prod_passes}{2.6}
\sbvdef{rest_passes10}{6.2}
\sbvdef{outside_pct10}{38}
\sbvdef{eta_ours10}{0.62}
\sbvdef{outside_pct20}{28}
\sbvdef{floor_kern10_ms}{3.02}
\sbvdef{floor_op10_ms}{4.83}
\sbvdef{floor_prod10_ms}{0.75}
\sbvdef{floor_pfx10_ms}{0.83}
\sbvdef{ko_ours10}{3.00}
\sbvdef{ko_ours20}{4.37}
\sbvdef{ko_dense_x10}{7.8}
\sbvdef{ko_dense_x20}{5.4}
\sbvdef{ko_fp8b64_x10}{1.44}
\sbvdef{ko_fp8b64_x20}{1.53}
\sbvdef{ko_fp8b128_x10}{1.78}
\sbvdef{ko_fp8b128_x20}{2.01}
\sbvdef{ko_bf16page_x10}{1.63}
\sbvdef{ko_bf16page_x20}{1.82}
\sbvdef{cudnn_fp8_kernel_ms}{4.30}
\sbvdef{cudnn_fp8_quant_ms}{4.13}
\sbvdef{cudnn_fp8_eta}{0.51}
\sbvdef{acc_svgear_tk}{19.14}
\sbvdef{acc_svgear_ta}{38.98}
\sbvdef{acc_svgear_eta}{0.33}
\sbvdef{acc_sol_tk}{12.06}
\sbvdef{acc_sol_ta}{0.93}
\sbvdef{acc_sol_eta}{0.93}
\sbvdef{acc_grp_tk}{3.55}
\sbvdef{acc_grp_ta}{6.98}
\sbvdef{acc_grp_eta}{0.34}
\sbvdef{acc_td}{25.73}
\sbvdef{line_t10}{1.506}
\sbvdef{line_spd10}{1.75}
\sbvdef{line_gen10}{1.52}
\sbvdef{line_psnr10}{21.23}
\sbvdef{line_ssim10}{0.757}
\sbvdef{line_lpips10}{0.230}
\sbvdef{line_t20}{1.593}
\sbvdef{line_spd20}{1.66}
\sbvdef{line_gen20}{1.46}
\sbvdef{line_psnr20}{23.43}
\sbvdef{line_ssim20}{0.810}
\sbvdef{line_lpips20}{0.158}
\sbvdef{line_t30}{1.688}
\sbvdef{line_spd30}{1.57}
\sbvdef{line_gen30}{1.40}
\sbvdef{line_psnr30}{25.11}
\sbvdef{line_ssim30}{0.843}
\sbvdef{line_lpips30}{0.122}
\sbvdef{line_t40}{1.769}
\sbvdef{line_spd40}{1.49}
\sbvdef{line_gen40}{1.36}
\sbvdef{line_psnr40}{26.52}
\sbvdef{line_ssim40}{0.875}
\sbvdef{line_lpips40}{0.100}
\sbvdef{line_t50}{1.857}
\sbvdef{line_spd50}{1.42}
\sbvdef{line_gen50}{1.31}
\sbvdef{line_psnr50}{27.71}
\sbvdef{line_ssim50}{0.901}
\sbvdef{line_lpips50}{0.078}
\sbvdef{line_t60}{1.941}
\sbvdef{line_spd60}{1.36}
\sbvdef{line_gen60}{1.27}
\sbvdef{line_psnr60}{28.43}
\sbvdef{line_ssim60}{0.908}
\sbvdef{line_lpips60}{0.071}
\sbvdef{line_dense}{2.643}
\sbvdef{lin_a}{1.418}
\sbvdef{lin_b}{0.887}
\sbvdef{lin_res_ms}{5}
\sbvdef{lin_ms_per_point}{0.18}
\sbvdef{line_gain_10_20}{2.2}
\sbvdef{line_gain_50_60}{0.7}
\sbvdef{fp8_all_exact_psnr}{32.9}
\sbvdef{cud10_s}{1.681}
\sbvdef{cud10_spd}{1.57}
\sbvdef{cud10_gen}{1.41}
\sbvdef{cud10_rho}{0.101}
\sbvdef{cud10_slower_pct}{12}
\sbvdef{cud10_psnr}{20.10}
\sbvdef{cud10_ssim}{0.715}
\sbvdef{cud10_lpips}{0.295}
\sbvdef{cud20_s}{1.796}
\sbvdef{cud20_spd}{1.47}
\sbvdef{cud20_gen}{1.34}
\sbvdef{cud20_rho}{0.201}
\sbvdef{cud20_slower_pct}{13}
\sbvdef{cud20_psnr}{21.58}
\sbvdef{cud20_ssim}{0.769}
\sbvdef{cud20_lpips}{0.229}
\sbvdef{cud30_s}{1.911}
\sbvdef{cud30_spd}{1.38}
\sbvdef{cud30_gen}{1.28}
\sbvdef{cud30_rho}{0.300}
\sbvdef{cud30_slower_pct}{13}
\sbvdef{cud30_psnr}{22.48}
\sbvdef{cud30_ssim}{0.790}
\sbvdef{cud30_lpips}{0.200}
\sbvdef{nbk10_s}{1.619}
\sbvdef{nbk10_spd}{1.63}
\sbvdef{nbk10_gen}{1.44}
\sbvdef{nbk10_rho}{0.099}
\sbvdef{nbk10_psnr}{20.12}
\sbvdef{nbk10_ssim}{0.728}
\sbvdef{nbk10_lpips}{0.265}
\sbvdef{nbk20_s}{1.798}
\sbvdef{nbk20_spd}{1.47}
\sbvdef{nbk20_gen}{1.34}
\sbvdef{nbk20_rho}{0.201}
\sbvdef{nbk20_psnr}{21.67}
\sbvdef{nbk20_ssim}{0.773}
\sbvdef{nbk20_lpips}{0.203}
\sbvdef{nbk30_s}{2.019}
\sbvdef{nbk30_spd}{1.31}
\sbvdef{nbk30_gen}{1.23}
\sbvdef{nbk30_rho}{0.300}
\sbvdef{nbk30_psnr}{22.84}
\sbvdef{nbk30_ssim}{0.803}
\sbvdef{nbk30_lpips}{0.169}
\sbvdef{nbk40_s}{2.191}
\sbvdef{nbk40_spd}{1.20}
\sbvdef{nbk40_gen}{1.16}
\sbvdef{nbk40_rho}{0.400}
\sbvdef{nbk40_psnr}{23.82}
\sbvdef{nbk40_ssim}{0.834}
\sbvdef{nbk40_lpips}{0.143}
\sbvdef{defn10_s}{1.514}
\sbvdef{defn10_spd}{1.74}
\sbvdef{defn10_gen}{1.51}
\sbvdef{defn10_rho}{0.100}
\sbvdef{defn30_s}{1.694}
\sbvdef{defn30_spd}{1.56}
\sbvdef{defn30_gen}{1.40}
\sbvdef{defn30_rho}{0.300}
\sbvdef{defn50_s}{1.863}
\sbvdef{defn50_spd}{1.42}
\sbvdef{defn50_gen}{1.30}
\sbvdef{defn50_rho}{0.495}
\sbvdef{sol10_s}{1.764}
\sbvdef{sol10_spd}{1.45}
\sbvdef{sol10_gen}{1.32}
\sbvdef{sol10_rho}{0.100}
\sbvdef{sol20_s}{2.053}
\sbvdef{sol20_spd}{1.28}
\sbvdef{sol20_gen}{1.21}
\sbvdef{sol20_rho}{0.200}
\sbvdef{ear10_s}{4.199}
\sbvdef{ear10_spd}{0.61}
\sbvdef{ear10_gen}{0.62}
\sbvdef{ear10_rho}{0.113}
\sbvdef{ear20_s}{4.830}
\sbvdef{ear20_spd}{0.54}
\sbvdef{ear20_gen}{0.57}
\sbvdef{ear20_rho}{0.202}
\sbvdef{dense_a_s}{2.560}
\sbvdef{dense_b_s}{2.620}
\sbvdef{sol10_psnr}{19.75}
\sbvdef{sol10_ssim}{0.709}
\sbvdef{sol10_lpips}{0.279}
\sbvdef{sol20_psnr}{21.20}
\sbvdef{sol20_ssim}{0.747}
\sbvdef{sol20_lpips}{0.222}
\sbvdef{ear10_psnr}{26.02}
\sbvdef{ear10_ssim}{0.866}
\sbvdef{ear10_lpips}{0.115}
\sbvdef{ear20_psnr}{26.74}
\sbvdef{ear20_ssim}{0.882}
\sbvdef{ear20_lpips}{0.104}
\sbvdef{ear10_qrho}{0.114}
\sbvdef{ear20_qrho}{0.204}
\sbvdef{svg2_10_psnr}{21.84}
\sbvdef{svg2_10_ssim}{0.750}
\sbvdef{svg2_10_lpips}{0.243}
\sbvdef{svg2_20_psnr}{23.18}
\sbvdef{svg2_20_ssim}{0.783}
\sbvdef{svg2_20_lpips}{0.200}
\sbvdef{ear_minus_def10}{4.8}
\sbvdef{ear_minus_def20}{3.3}
\sbvdef{ear_minus_sched10}{4.1}
\sbvdef{ear_minus_cand10}{2.7}
\sbvdef{ear_minus_cand20}{1.0}
\sbvdef{sol_minus_def10}{$-$1.5}
\sbvdef{sol_minus_def20}{$-$2.2}
\sbvdef{svg2_minus_def10}{+0.6}
\sbvdef{svg2_minus_def20}{$-$0.3}
\sbvdef{cud10_pair}{$-$1.13}
\sbvdef{cud10_pair_se}{0.27}
\sbvdef{cud10_pair_wins}{1 of 8}
\sbvdef{nbk10_pair}{$-$1.11}
\sbvdef{nbk10_pair_se}{0.23}
\sbvdef{nbk10_pair_wins}{1 of 8}
\sbvdef{nbk30_pair}{$-$2.27}
\sbvdef{nbk30_pair_se}{0.53}
\sbvdef{nbk30_pair_wins}{0 of 8}
\sbvdef{len_five_dense}{2.64}
\sbvdef{len_five_spd10}{1.75}
\sbvdef{len_five_gen10}{1.52}
\sbvdef{len_five_s10}{1.51}
\sbvdef{len_five_spd20}{1.66}
\sbvdef{len_five_gen20}{1.46}
\sbvdef{len_five_s20}{1.59}
\sbvdef{len_ten_dense}{7.73}
\sbvdef{len_ten_spd10}{2.33}
\sbvdef{len_ten_gen10}{1.83}
\sbvdef{len_ten_s10}{3.32}
\sbvdef{len_ten_spd20}{2.10}
\sbvdef{len_ten_gen20}{1.71}
\sbvdef{len_ten_s20}{3.68}
\sbvdef{len_fourteen_dense}{13.94}
\sbvdef{len_fourteen_spd10}{2.64}
\sbvdef{len_fourteen_gen10}{1.98}
\sbvdef{len_fourteen_s10}{5.29}
\sbvdef{len_fourteen_spd20}{2.38}
\sbvdef{len_fourteen_gen20}{1.85}
\sbvdef{len_fourteen_s20}{5.87}
\sbvdef{xjob_ten_10_pct}{10}
\sbvdef{dt_five_10_ms}{$-$0.17}
\sbvdef{dt_five_10_gen}{$-$0.3}
\sbvdef{dt_five_10_db}{$-$0.04}
\sbvdef{dt_five_10_se}{0.08}
\sbvdef{dt_five_20_ms}{$-$0.22}
\sbvdef{dt_five_20_gen}{$-$0.4}
\sbvdef{dt_five_20_db}{+0.08}
\sbvdef{dt_five_20_se}{0.14}
\sbvdef{dt_ten_10_ms}{$-$0.60}
\sbvdef{dt_ten_10_gen}{$-$1.2}
\sbvdef{dt_ten_10_db}{+0.12}
\sbvdef{dt_ten_10_se}{0.05}
\sbvdef{dt_ten_20_ms}{$-$0.69}
\sbvdef{dt_ten_20_gen}{$-$1.3}
\sbvdef{dt_ten_20_db}{+0.33}
\sbvdef{dt_ten_20_se}{0.15}
\sbvdef{dt_fourteen_10_ms}{$-$2.21}
\sbvdef{dt_fourteen_10_gen}{$-$4.0}
\sbvdef{dt_fourteen_10_db}{$-$0.04}
\sbvdef{dt_fourteen_10_se}{0.02}
\sbvdef{dt_fourteen_20_ms}{$-$2.12}
\sbvdef{dt_fourteen_20_gen}{$-$3.9}
\sbvdef{dt_fourteen_20_db}{+0.08}
\sbvdef{dt_fourteen_20_se}{0.05}
\sbvdef{ord_five_10_all}{+2.06}
\sbvdef{ord_five_10_all_se}{0.42}
\sbvdef{ord_five_10_clean}{+2.04}
\sbvdef{ord_five_10_clean_se}{0.55}
\sbvdef{ord_five_20_all}{+2.33}
\sbvdef{ord_five_20_all_se}{0.44}
\sbvdef{ord_five_20_clean}{+2.46}
\sbvdef{ord_five_20_clean_se}{0.43}
\sbvdef{ord_ten_10_all}{+0.90}
\sbvdef{ord_ten_10_all_se}{0.35}
\sbvdef{ord_ten_10_clean}{+0.93}
\sbvdef{ord_ten_10_clean_se}{0.55}
\sbvdef{ord_ten_20_all}{+1.05}
\sbvdef{ord_ten_20_all_se}{0.37}
\sbvdef{ord_ten_20_clean}{+0.73}
\sbvdef{ord_ten_20_clean_se}{0.52}
\sbvdef{ord_add_five_10_ms}{0.42}
\sbvdef{ord_add_five_20_ms}{0.46}
\sbvdef{ord_add_ten_10_ms}{1.36}
\sbvdef{ord_add_ten_20_ms}{1.43}
\sbvdef{dom10_tc}{1.539}
\sbvdef{dom10_td}{1.559}
\sbvdef{dom10_qd}{22.62}
\sbvdef{dom10_diff}{+0.67}
\sbvdef{dom10_diff_se}{0.41}
\sbvdef{dom10_clean}{+0.72}
\sbvdef{dom10_clean_se}{0.59}
\sbvdef{dom20_tc}{1.628}
\sbvdef{dom20_td}{1.654}
\sbvdef{dom20_qd}{24.45}
\sbvdef{dom20_diff}{+1.31}
\sbvdef{dom20_diff_se}{0.48}
\sbvdef{dom20_clean}{+1.13}
\sbvdef{dom20_clean_se}{0.65}
\sbvdef{def5_10_psnr}{21.23}
\sbvdef{def5_10_ssim}{0.757}
\sbvdef{def5_10_lpips}{0.230}
\sbvdef{def5_20_psnr}{23.43}
\sbvdef{def5_20_ssim}{0.810}
\sbvdef{def5_20_lpips}{0.158}
\sbvdef{cand5_10_psnr}{23.29}
\sbvdef{cand5_10_ssim}{0.810}
\sbvdef{cand5_10_lpips}{0.182}
\sbvdef{cand5_20_psnr}{25.76}
\sbvdef{cand5_20_ssim}{0.872}
\sbvdef{cand5_20_lpips}{0.113}
\sbvdef{def10_10_psnr}{20.98}
\sbvdef{def10_10_ssim}{0.731}
\sbvdef{def10_10_lpips}{0.216}
\sbvdef{def10_20_psnr}{23.02}
\sbvdef{def10_20_ssim}{0.786}
\sbvdef{def10_20_lpips}{0.159}
\sbvdef{def14_10_psnr}{21.42}
\sbvdef{def14_10_ssim}{0.703}
\sbvdef{def14_10_lpips}{0.217}
\sbvdef{def14_20_psnr}{22.77}
\sbvdef{def14_20_ssim}{0.747}
\sbvdef{def14_20_lpips}{0.166}
\sbvdef{sched_front10_psnr}{21.87}
\sbvdef{sched_front10_ssim}{0.760}
\sbvdef{sched_front10_lpips}{0.220}
\sbvdef{sched_flat10_psnr}{21.23}
\sbvdef{sched_flat10_ssim}{0.757}
\sbvdef{sched_flat10_lpips}{0.230}
\sbvdef{sched_front_gain}{+0.64}
\sbvdef{sched_front_se}{0.20}
\sbvdef{sched_front_wins}{8 of 8}
\sbvdef{sched_ramp_gain}{+0.62}
\sbvdef{sched_ramp_se}{0.27}
\sbvdef{sched_ramp_wins}{6 of 8}
\sbvdef{sched_rev_gain}{$-$0.75}
\sbvdef{sched_rev_se}{0.29}
\sbvdef{sched_rev_wins}{1 of 8}
\sbvdef{tok_add_ms}{0.02}
\sbvdef{tok_psnr10}{+0.23}
\sbvdef{tok_psnr20}{$-$0.04}
\sbvdef{lvl_pass_ms}{0.42}
\sbvdef{lvl_inkernel_ms}{0.02}
\sbvdef{share_qk}{46.6}
\sbvdef{share_pv}{46.6}
\sbvdef{share_den}{5.8}
\sbvdef{share_route}{0.7}
\sbvdef{share_level}{0.3}
\sbvdef{grp10_rho_eq}{0.41}
\sbvdef{grp10_def_eq}{26.59}
\sbvdef{grp10_gap}{2.2}
\sbvdef{grp10_gap_se}{0.35}
\sbvdef{grp20_rho_eq}{0.48}
\sbvdef{grp20_def_eq}{27.50}
\sbvdef{grp20_gap}{1.0}
\sbvdef{grp20_gap_se}{0.64}
\sbvdef{grp10_above}{3.1}
\sbvdef{grp20_above}{3.1}
\sbvdef{grp10_psnr}{24.38}
\sbvdef{grp20_psnr}{26.50}
\sbvdef{grp_op_ms}{10.97}
\sbvdef{grp_ours_op_ms}{5.72}
\sbvdef{grp_update_ms}{3.16}
\sbvdef{grp_gather_ms}{0.23}
\sbvdef{rc_nbk10}{0.0994}
\sbvdef{rc_nbk20}{0.2000}
\sbvdef{rc_def10}{0.0999}
\sbvdef{rc_def20}{0.1991}
\sbvdef{rc_cud10}{0.1016}
\sbvdef{rc_cud20}{0.2011}
\sbvdef{rc_sol10}{0.0995}
\sbvdef{rc_sol20}{0.1987}
\sbvdef{noise_mean}{$-$0.25}
\sbvdef{noise_se}{0.41}
\sbvdef{noise_min}{$-$1.30}
\sbvdef{noise_max}{+0.48}
\sbvdef{cap14_20_pct}{0.5}
\sbvdef{cap14_20_units}{3072}
\sbvdef{cap14_30_pct}{3.6}
\sbvdef{cap14_30_units}{3072}
\sbvdef{cap10_50_pct}{3.6}
\sbvdef{cap10_50_units}{3072}
\sbvdef{sched_front_hi}{0.20}
\sbvdef{sched_front_n}{6}
\sbvdef{sched_front_lo}{0.082}
\sbvdef{sched_ncalls}{39}
\sbvdef{sched_front_exec}{0.1004}
\sbvdef{sched_front_maxdev}{12}

\sbvdef{kb_dense_ms}{23.9}
\sbvdef{kb_ours10_ms}{3.4}
\sbvdef{kb_ours20_ms}{4.7}
\sbvdef{kb_fp8_10_ms}{3.5}
\sbvdef{kb_fp8_20_ms}{5.5}
\sbvdef{kb_bf16_10_ms}{5.3}
\sbvdef{kb_bf16_20_ms}{8.2}
\sbvdef{kb_dense_x10}{7.1}
\sbvdef{kb_dense_x20}{5.0}
\sbvdef{kb_bf16_x10}{1.6}
\sbvdef{kb_bf16_x20}{1.7}
\sbvdef{kb_fp8_ahead10_pct}{5}
\sbvdef{kb_fp8_ahead20_pct}{16}
\sbvdef{kb_err_x10}{1.3}
\sbvdef{kb_err_x20}{1.5}
\sbvdef{kb_fp8_ahead10_ms_ours}{3.4}
\sbvdef{kb_ours10_err}{0.20}
\sbvdef{kb_fp8_10_err}{0.26}
\sbvdef{kb_fp8_20_err}{0.18}

\sbvdef{ef_gen5_10}{1.52}
\sbvdef{ef_gen10_10}{1.82}
\sbvdef{ef_gen14_10}{1.98}
\sbvdef{ef_gen5_20}{1.46}
\sbvdef{ef_gen10_20}{1.72}
\sbvdef{ef_gen14_20}{1.86}
\sbvdef{ef_gen5_30}{1.41}
\sbvdef{ef_gen10_30}{1.61}
\sbvdef{ef_gen14_30}{1.75}
\sbvdef{kb_dense_x30}{3.8}
\sbvdef{kb_fp8_x10}{6.8}
\sbvdef{kb_bf16dense_x10}{4.5}
\sbvdef{kb10_dense_x10}{8.6}
\sbvdef{kb14_dense_x10}{9.1}
\sbvdef{kb3_fp8_lo_pct}{4}
\sbvdef{kb3_fp8_hi_pct}{20}
\sbvdef{kb3_bf16_lo_x}{1.6}
\sbvdef{kb3_bf16_hi_x}{2.0}

\sbvdef{b5_rec10_psnr}{22.41}
\sbvdef{b5_rec10_p1}{22.4}
\sbvdef{b5_rec10_ssim}{0.809}
\sbvdef{b5_rec10_lpips}{0.199}
\sbvdef{b5_rec10_rho}{10.1}
\sbvdef{b5_rec10_spars}{89.9}
\sbvdef{b5_rec10_gen}{1.52}
\sbvdef{b5_ord10_psnr}{21.77}
\sbvdef{b5_ord10_p1}{21.8}
\sbvdef{b5_ord10_ssim}{0.800}
\sbvdef{b5_ord10_lpips}{0.207}
\sbvdef{b5_ord10_rho}{10.1}
\sbvdef{b5_ord10_spars}{89.9}
\sbvdef{b5_ord10_gen}{1.52}
\sbvdef{b5_base10_psnr}{20.34}
\sbvdef{b5_base10_p1}{20.3}
\sbvdef{b5_base10_ssim}{0.764}
\sbvdef{b5_base10_lpips}{0.244}
\sbvdef{b5_base10_rho}{10.0}
\sbvdef{b5_base10_spars}{90.0}
\sbvdef{b5_base10_gen}{1.52}
\sbvdef{b5_sol10_psnr}{18.82}
\sbvdef{b5_sol10_p1}{18.8}
\sbvdef{b5_sol10_ssim}{0.713}
\sbvdef{b5_sol10_lpips}{0.301}
\sbvdef{b5_sol10_rho}{10.0}
\sbvdef{b5_sol10_spars}{90.0}
\sbvdef{b5_sol10_gen}{1.34}
\sbvdef{b5_svgb10_psnr}{20.61}
\sbvdef{b5_svgb10_p1}{20.6}
\sbvdef{b5_svgb10_ssim}{0.763}
\sbvdef{b5_svgb10_lpips}{0.265}
\sbvdef{b5_svgb10_rho}{10.0}
\sbvdef{b5_svgb10_spars}{90.0}
\sbvdef{b5_svgb10_gen}{1.11}
\sbvdef{b5_ear10_psnr}{24.34}
\sbvdef{b5_ear10_p1}{24.3}
\sbvdef{b5_ear10_ssim}{0.851}
\sbvdef{b5_ear10_lpips}{0.139}
\sbvdef{b5_ear10_rho}{11.4}
\sbvdef{b5_ear10_spars}{88.6}
\sbvdef{b5_ear10_gen}{0.99}
\sbvdef{b5_rec20_psnr}{24.53}
\sbvdef{b5_rec20_p1}{24.5}
\sbvdef{b5_rec20_ssim}{0.855}
\sbvdef{b5_rec20_lpips}{0.139}
\sbvdef{b5_rec20_rho}{20.0}
\sbvdef{b5_rec20_spars}{80.0}
\sbvdef{b5_rec20_gen}{1.46}
\sbvdef{b5_ord20_psnr}{23.66}
\sbvdef{b5_ord20_p1}{23.7}
\sbvdef{b5_ord20_ssim}{0.838}
\sbvdef{b5_ord20_lpips}{0.152}
\sbvdef{b5_ord20_rho}{20.1}
\sbvdef{b5_ord20_spars}{79.9}
\sbvdef{b5_ord20_gen}{1.46}
\sbvdef{b5_base20_psnr}{22.22}
\sbvdef{b5_base20_p1}{22.2}
\sbvdef{b5_base20_ssim}{0.811}
\sbvdef{b5_base20_lpips}{0.178}
\sbvdef{b5_base20_rho}{20.0}
\sbvdef{b5_base20_spars}{80.0}
\sbvdef{b5_base20_gen}{1.46}
\sbvdef{b5_svgb20_psnr}{21.88}
\sbvdef{b5_svgb20_p1}{21.9}
\sbvdef{b5_svgb20_ssim}{0.793}
\sbvdef{b5_svgb20_lpips}{0.220}
\sbvdef{b5_svgb20_rho}{19.8}
\sbvdef{b5_svgb20_spars}{80.2}
\sbvdef{b5_svgb20_gen}{1.03}
\sbvdef{b5_ear20_psnr}{25.14}
\sbvdef{b5_ear20_p1}{25.1}
\sbvdef{b5_ear20_ssim}{0.869}
\sbvdef{b5_ear20_lpips}{0.126}
\sbvdef{b5_ear20_rho}{20.2}
\sbvdef{b5_ear20_spars}{79.8}
\sbvdef{b5_ear20_gen}{0.93}
\sbvdef{b5_earf20_psnr}{25.16}
\sbvdef{b5_earf20_p1}{25.2}
\sbvdef{b5_earf20_ssim}{0.870}
\sbvdef{b5_earf20_lpips}{0.125}
\sbvdef{b5_earf20_rho}{20.2}
\sbvdef{b5_earf20_spars}{79.8}
\sbvdef{b5_earf20_gen}{0.92}
\sbvdef{b5_rec30_psnr}{25.42}
\sbvdef{b5_rec30_p1}{25.4}
\sbvdef{b5_rec30_ssim}{0.875}
\sbvdef{b5_rec30_lpips}{0.117}
\sbvdef{b5_rec30_rho}{30.0}
\sbvdef{b5_rec30_spars}{70.0}
\sbvdef{b5_rec30_gen}{1.41}
\sbvdef{b5_base30_psnr}{23.73}
\sbvdef{b5_base30_p1}{23.7}
\sbvdef{b5_base30_ssim}{0.848}
\sbvdef{b5_base30_lpips}{0.138}
\sbvdef{b5_base30_rho}{29.9}
\sbvdef{b5_base30_spars}{70.1}
\sbvdef{b5_base30_gen}{1.40}
\sbvdef{b5_anchor_lo}{1.447}
\sbvdef{b5_anchor_hi}{1.463}
\sbvdef{b5_anchor_n}{two}
\sbvdef{b5_ref_psnr}{35.2}
\sbvdef{b5_ref_ssim}{0.974}
\sbvdef{b5_ref_lpips}{0.022}
\sbvdef{b10_rec10_psnr}{23.27}
\sbvdef{b10_rec10_p1}{23.3}
\sbvdef{b10_rec10_ssim}{0.822}
\sbvdef{b10_rec10_lpips}{0.178}
\sbvdef{b10_rec10_rho}{10.0}
\sbvdef{b10_rec10_spars}{90.0}
\sbvdef{b10_rec10_gen}{1.82}
\sbvdef{b10_ord10_psnr}{22.60}
\sbvdef{b10_ord10_p1}{22.6}
\sbvdef{b10_ord10_ssim}{0.812}
\sbvdef{b10_ord10_lpips}{0.188}
\sbvdef{b10_ord10_rho}{10.0}
\sbvdef{b10_ord10_spars}{90.0}
\sbvdef{b10_ord10_gen}{1.82}
\sbvdef{b10_base10_psnr}{20.78}
\sbvdef{b10_base10_p1}{20.8}
\sbvdef{b10_base10_ssim}{0.766}
\sbvdef{b10_base10_lpips}{0.232}
\sbvdef{b10_base10_rho}{9.9}
\sbvdef{b10_base10_spars}{90.1}
\sbvdef{b10_base10_gen}{1.83}
\sbvdef{b10_sol10_psnr}{19.23}
\sbvdef{b10_sol10_p1}{19.2}
\sbvdef{b10_sol10_ssim}{0.721}
\sbvdef{b10_sol10_lpips}{0.288}
\sbvdef{b10_sol10_rho}{10.0}
\sbvdef{b10_sol10_spars}{90.0}
\sbvdef{b10_sol10_gen}{1.47}
\sbvdef{b10_svgb10_psnr}{21.19}
\sbvdef{b10_svgb10_p1}{21.2}
\sbvdef{b10_svgb10_ssim}{0.770}
\sbvdef{b10_svgb10_lpips}{0.257}
\sbvdef{b10_svgb10_rho}{9.9}
\sbvdef{b10_svgb10_spars}{90.1}
\sbvdef{b10_svgb10_gen}{1.39}
\sbvdef{b10_ear10_psnr}{25.10}
\sbvdef{b10_ear10_p1}{25.1}
\sbvdef{b10_ear10_ssim}{0.858}
\sbvdef{b10_ear10_lpips}{0.130}
\sbvdef{b10_ear10_rho}{11.0}
\sbvdef{b10_ear10_spars}{89.0}
\sbvdef{b10_ear10_gen}{1.28}
\sbvdef{b10_rec20_psnr}{25.36}
\sbvdef{b10_rec20_p1}{25.4}
\sbvdef{b10_rec20_ssim}{0.867}
\sbvdef{b10_rec20_lpips}{0.124}
\sbvdef{b10_rec20_rho}{19.9}
\sbvdef{b10_rec20_spars}{80.1}
\sbvdef{b10_rec20_gen}{1.72}
\sbvdef{b10_ord20_psnr}{24.51}
\sbvdef{b10_ord20_p1}{24.5}
\sbvdef{b10_ord20_ssim}{0.853}
\sbvdef{b10_ord20_lpips}{0.135}
\sbvdef{b10_ord20_rho}{20.0}
\sbvdef{b10_ord20_spars}{80.0}
\sbvdef{b10_ord20_gen}{1.72}
\sbvdef{b10_base20_psnr}{22.67}
\sbvdef{b10_base20_p1}{22.7}
\sbvdef{b10_base20_ssim}{0.814}
\sbvdef{b10_base20_lpips}{0.169}
\sbvdef{b10_base20_rho}{19.9}
\sbvdef{b10_base20_spars}{80.1}
\sbvdef{b10_base20_gen}{1.72}
\sbvdef{b10_svgb20_psnr}{22.47}
\sbvdef{b10_svgb20_p1}{22.5}
\sbvdef{b10_svgb20_ssim}{0.797}
\sbvdef{b10_svgb20_lpips}{0.213}
\sbvdef{b10_svgb20_rho}{20.5}
\sbvdef{b10_svgb20_spars}{79.5}
\sbvdef{b10_svgb20_gen}{1.24}
\sbvdef{b10_ear20_psnr}{25.72}
\sbvdef{b10_ear20_p1}{25.7}
\sbvdef{b10_ear20_ssim}{0.873}
\sbvdef{b10_ear20_lpips}{0.119}
\sbvdef{b10_ear20_rho}{19.6}
\sbvdef{b10_ear20_spars}{80.4}
\sbvdef{b10_ear20_gen}{1.19}
\sbvdef{b10_earf20_psnr}{25.66}
\sbvdef{b10_earf20_p1}{25.7}
\sbvdef{b10_earf20_ssim}{0.871}
\sbvdef{b10_earf20_lpips}{0.121}
\sbvdef{b10_earf20_rho}{19.6}
\sbvdef{b10_earf20_spars}{80.4}
\sbvdef{b10_earf20_gen}{1.18}
\sbvdef{b10_rec30_psnr}{26.48}
\sbvdef{b10_rec30_p1}{26.5}
\sbvdef{b10_rec30_ssim}{0.887}
\sbvdef{b10_rec30_lpips}{0.100}
\sbvdef{b10_rec30_rho}{29.8}
\sbvdef{b10_rec30_spars}{70.2}
\sbvdef{b10_rec30_gen}{1.61}
\sbvdef{b10_base30_psnr}{24.18}
\sbvdef{b10_base30_p1}{24.2}
\sbvdef{b10_base30_ssim}{0.847}
\sbvdef{b10_base30_lpips}{0.129}
\sbvdef{b10_base30_rho}{29.9}
\sbvdef{b10_base30_spars}{70.1}
\sbvdef{b10_base30_gen}{1.61}
\sbvdef{b10_anchor_lo}{1.706}
\sbvdef{b10_anchor_hi}{1.720}
\sbvdef{b10_anchor_n}{five}
\sbvdef{b10_ref_psnr}{35.6}
\sbvdef{b10_ref_ssim}{0.974}
\sbvdef{b10_ref_lpips}{0.021}
\sbvdef{b14_rec10_psnr}{20.00}
\sbvdef{b14_rec10_p1}{20.0}
\sbvdef{b14_rec10_ssim}{0.794}
\sbvdef{b14_rec10_lpips}{0.209}
\sbvdef{b14_rec10_rho}{9.9}
\sbvdef{b14_rec10_spars}{90.1}
\sbvdef{b14_rec10_gen}{1.98}
\sbvdef{b14_ord10_psnr}{19.07}
\sbvdef{b14_ord10_p1}{19.1}
\sbvdef{b14_ord10_ssim}{0.776}
\sbvdef{b14_ord10_lpips}{0.231}
\sbvdef{b14_ord10_rho}{10.0}
\sbvdef{b14_ord10_spars}{90.0}
\sbvdef{b14_ord10_gen}{1.97}
\sbvdef{b14_base10_psnr}{17.79}
\sbvdef{b14_base10_p1}{17.8}
\sbvdef{b14_base10_ssim}{0.738}
\sbvdef{b14_base10_lpips}{0.272}
\sbvdef{b14_base10_rho}{9.9}
\sbvdef{b14_base10_spars}{90.1}
\sbvdef{b14_base10_gen}{1.97}
\sbvdef{b14_sol10_psnr}{16.60}
\sbvdef{b14_sol10_p1}{16.6}
\sbvdef{b14_sol10_ssim}{0.693}
\sbvdef{b14_sol10_lpips}{0.324}
\sbvdef{b14_sol10_rho}{10.0}
\sbvdef{b14_sol10_spars}{90.0}
\sbvdef{b14_sol10_gen}{1.55}
\sbvdef{b14_svgb10_psnr}{17.83}
\sbvdef{b14_svgb10_p1}{17.8}
\sbvdef{b14_svgb10_ssim}{0.728}
\sbvdef{b14_svgb10_lpips}{0.322}
\sbvdef{b14_svgb10_rho}{10.0}
\sbvdef{b14_svgb10_spars}{90.0}
\sbvdef{b14_svgb10_gen}{1.55}
\sbvdef{b14_ear10_psnr}{20.67}
\sbvdef{b14_ear10_p1}{20.7}
\sbvdef{b14_ear10_ssim}{0.811}
\sbvdef{b14_ear10_lpips}{0.190}
\sbvdef{b14_ear10_rho}{10.9}
\sbvdef{b14_ear10_spars}{89.1}
\sbvdef{b14_ear10_gen}{1.46}
\sbvdef{b14_rec20_psnr}{21.30}
\sbvdef{b14_rec20_p1}{21.3}
\sbvdef{b14_rec20_ssim}{0.830}
\sbvdef{b14_rec20_lpips}{0.164}
\sbvdef{b14_rec20_rho}{19.8}
\sbvdef{b14_rec20_spars}{80.2}
\sbvdef{b14_rec20_gen}{1.86}
\sbvdef{b14_ord20_psnr}{20.65}
\sbvdef{b14_ord20_p1}{20.6}
\sbvdef{b14_ord20_ssim}{0.815}
\sbvdef{b14_ord20_lpips}{0.177}
\sbvdef{b14_ord20_rho}{20.0}
\sbvdef{b14_ord20_spars}{80.0}
\sbvdef{b14_ord20_gen}{1.85}
\sbvdef{b14_base20_psnr}{19.52}
\sbvdef{b14_base20_p1}{19.5}
\sbvdef{b14_base20_ssim}{0.789}
\sbvdef{b14_base20_lpips}{0.205}
\sbvdef{b14_base20_rho}{19.9}
\sbvdef{b14_base20_spars}{80.1}
\sbvdef{b14_base20_gen}{1.83}
\sbvdef{b14_svgb20_psnr}{18.65}
\sbvdef{b14_svgb20_p1}{18.7}
\sbvdef{b14_svgb20_ssim}{0.751}
\sbvdef{b14_svgb20_lpips}{0.285}
\sbvdef{b14_svgb20_rho}{19.6}
\sbvdef{b14_svgb20_spars}{80.4}
\sbvdef{b14_svgb20_gen}{1.36}
\sbvdef{b14_ear20_psnr}{21.01}
\sbvdef{b14_ear20_p1}{21.0}
\sbvdef{b14_ear20_ssim}{0.821}
\sbvdef{b14_ear20_lpips}{0.180}
\sbvdef{b14_ear20_rho}{19.7}
\sbvdef{b14_ear20_spars}{80.3}
\sbvdef{b14_ear20_gen}{1.30}
\sbvdef{b14_earf20_psnr}{21.22}
\sbvdef{b14_earf20_p1}{21.2}
\sbvdef{b14_earf20_ssim}{0.826}
\sbvdef{b14_earf20_lpips}{0.175}
\sbvdef{b14_earf20_rho}{19.6}
\sbvdef{b14_earf20_spars}{80.4}
\sbvdef{b14_earf20_gen}{1.30}
\sbvdef{b14_rec30_psnr}{22.00}
\sbvdef{b14_rec30_p1}{22.0}
\sbvdef{b14_rec30_ssim}{0.848}
\sbvdef{b14_rec30_lpips}{0.143}
\sbvdef{b14_rec30_rho}{29.8}
\sbvdef{b14_rec30_spars}{70.2}
\sbvdef{b14_rec30_gen}{1.75}
\sbvdef{b14_base30_psnr}{20.75}
\sbvdef{b14_base30_p1}{20.8}
\sbvdef{b14_base30_ssim}{0.822}
\sbvdef{b14_base30_lpips}{0.164}
\sbvdef{b14_base30_rho}{29.8}
\sbvdef{b14_base30_spars}{70.2}
\sbvdef{b14_base30_gen}{1.74}
\sbvdef{b14_anchor_lo}{1.856}
\sbvdef{b14_anchor_hi}{1.864}
\sbvdef{b14_anchor_n}{six}
\sbvdef{b14_ref_psnr}{28.1}
\sbvdef{b14_ref_ssim}{0.946}
\sbvdef{b14_ref_lpips}{0.044}
\sbvdef{b5_rec10_kc}{0.100}
\sbvdef{b14_cap20_pct}{0.4}
\sbvdef{b14_cap30_pct}{3.2}
\sbvdef{gate_n}{540}
\sbvdef{gate_ident}{536}
\sbvdef{gate_diff}{four}
\sbvdef{gate_qdiff_pct}{0.03}
\sbvdef{b14l_rec20_gen}{1.86}
\sbvdef{b14l_ord20_gen}{1.85}
\sbvdef{b14l_base20_gen}{1.83}
\sbvdef{pc5_psnr_10}{19.1}
\sbvdef{pc5_x_10}{1.43}
\sbvdef{pc5_psnr_20}{20.4}
\sbvdef{pc5_x_20}{1.32}
\sbvdef{pc5_psnr_30}{21.4}
\sbvdef{pc5_x_30}{1.23}
\sbvdef{pc5_psnr_40}{22.1}
\sbvdef{pc5_x_40}{1.14}
\sbvdef{pc5_psnr_50}{23.2}
\sbvdef{pc5_x_50}{1.09}
\sbvdef{pc5_psnr_60}{24.4}
\sbvdef{pc5_x_60}{1.02}
\sbvdef{pc5_psnr_70}{25.7}
\sbvdef{pc5_x_70}{0.96}
\sbvdef{pc5_psnr_80}{27.4}
\sbvdef{pc5_x_80}{0.92}
\sbvdef{pc5_psnr_90}{29.9}
\sbvdef{pc5_x_90}{0.88}
\sbvdef{pc5_psnr_100}{35.2}
\sbvdef{pc5_x_100}{0.85}
\sbvdef{c5_rec10_eqrho}{43}
\sbvdef{c5_rec10_eqx}{1.13}
\sbvdef{c5_ord10_eqrho}{36}
\sbvdef{c5_ord10_eqx}{1.18}
\sbvdef{c5_base10_eqrho}{20}
\sbvdef{c5_base10_eqx}{1.33}
\sbvdef{c5_svgb10_eqrho}{22}
\sbvdef{c5_svgb10_eqx}{1.30}
\sbvdef{c5_ear10_eqrho}{60}
\sbvdef{c5_ear10_eqx}{1.02}
\sbvdef{c5_rec20_eqrho}{61}
\sbvdef{c5_rec20_eqx}{1.02}
\sbvdef{c5_ord20_eqrho}{54}
\sbvdef{c5_ord20_eqx}{1.06}
\sbvdef{c5_base20_eqrho}{41}
\sbvdef{c5_base20_eqx}{1.14}
\sbvdef{c5_svgb20_eqrho}{37}
\sbvdef{c5_svgb20_eqx}{1.16}
\sbvdef{c5_ear20_eqrho}{66}
\sbvdef{c5_ear20_eqx}{0.99}
\sbvdef{c5_earf20_eqrho}{66}
\sbvdef{c5_earf20_eqx}{0.99}
\sbvdef{c5_rec30_eqrho}{68}
\sbvdef{c5_rec30_eqx}{0.97}
\sbvdef{c5_base30_eqrho}{54}
\sbvdef{c5_base30_eqx}{1.06}
\sbvdef{pc10_psnr_10}{19.7}
\sbvdef{pc10_x_10}{1.68}
\sbvdef{pc10_psnr_20}{21.1}
\sbvdef{pc10_x_20}{1.49}
\sbvdef{pc10_psnr_30}{22.1}
\sbvdef{pc10_x_30}{1.36}
\sbvdef{pc10_psnr_40}{23.0}
\sbvdef{pc10_x_40}{1.23}
\sbvdef{pc10_psnr_50}{23.9}
\sbvdef{pc10_x_50}{1.14}
\sbvdef{pc10_psnr_60}{24.9}
\sbvdef{pc10_x_60}{1.05}
\sbvdef{pc10_psnr_70}{26.4}
\sbvdef{pc10_x_70}{0.97}
\sbvdef{pc10_psnr_80}{28.7}
\sbvdef{pc10_x_80}{0.91}
\sbvdef{pc10_psnr_90}{31.7}
\sbvdef{pc10_x_90}{0.86}
\sbvdef{pc10_psnr_100}{35.6}
\sbvdef{pc10_x_100}{0.83}
\sbvdef{c10_rec10_eqrho}{43}
\sbvdef{c10_rec10_eqx}{1.20}
\sbvdef{c10_ord10_eqrho}{35}
\sbvdef{c10_ord10_eqx}{1.29}
\sbvdef{c10_base10_eqrho}{18}
\sbvdef{c10_base10_eqx}{1.53}
\sbvdef{c10_svgb10_eqrho}{21}
\sbvdef{c10_svgb10_eqx}{1.48}
\sbvdef{c10_ear10_eqrho}{61}
\sbvdef{c10_ear10_eqx}{1.04}
\sbvdef{c10_rec20_eqrho}{63}
\sbvdef{c10_rec20_eqx}{1.03}
\sbvdef{c10_ord20_eqrho}{56}
\sbvdef{c10_ord20_eqx}{1.08}
\sbvdef{c10_base20_eqrho}{36}
\sbvdef{c10_base20_eqx}{1.28}
\sbvdef{c10_svgb20_eqrho}{34}
\sbvdef{c10_svgb20_eqx}{1.31}
\sbvdef{c10_ear20_eqrho}{65}
\sbvdef{c10_ear20_eqx}{1.01}
\sbvdef{c10_earf20_eqrho}{65}
\sbvdef{c10_earf20_eqx}{1.01}
\sbvdef{c10_rec30_eqrho}{70}
\sbvdef{c10_rec30_eqx}{0.97}
\sbvdef{c10_base30_eqrho}{53}
\sbvdef{c10_base30_eqx}{1.11}
\sbvdef{lad5_plain_10_psnr}{19.15}
\sbvdef{lad5_plain_10_p1}{19.1}
\sbvdef{lad5_plain_10_gen}{1.43}
\sbvdef{lad5_kern_10_psnr}{18.42}
\sbvdef{lad5_kern_10_p1}{18.4}
\sbvdef{lad5_kern_10_gen}{1.52}
\sbvdef{lad5_mean_10_psnr}{18.36}
\sbvdef{lad5_mean_10_p1}{18.4}
\sbvdef{lad5_mean_10_gen}{1.52}
\sbvdef{lad5_base_10_psnr}{20.22}
\sbvdef{lad5_base_10_p1}{20.2}
\sbvdef{lad5_base_10_gen}{1.52}
\sbvdef{lad5_base_10_eqrho}{19}
\sbvdef{lad5_base_10_eqx}{1.34}
\sbvdef{lad5_base_10_rel}{0.88}
\sbvdef{lad5_ord_10_psnr}{21.77}
\sbvdef{lad5_ord_10_p1}{21.8}
\sbvdef{lad5_ord_10_gen}{1.50}
\sbvdef{lad5_ord_10_eqrho}{36}
\sbvdef{lad5_ord_10_eqx}{1.18}
\sbvdef{lad5_ord_10_rel}{0.78}
\sbvdef{lad5_rec_10_psnr}{22.41}
\sbvdef{lad5_rec_10_p1}{22.4}
\sbvdef{lad5_rec_10_gen}{1.50}
\sbvdef{lad5_rec_10_eqrho}{43}
\sbvdef{lad5_rec_10_eqx}{1.13}
\sbvdef{lad5_rec_10_rel}{0.75}
\sbvdef{ladv_g128_10_psnr}{18.44}
\sbvdef{ladv_ours_10_psnr}{18.30}
\sbvdef{lad5_plain_20_psnr}{20.39}
\sbvdef{lad5_plain_20_p1}{20.4}
\sbvdef{lad5_plain_20_gen}{1.33}
\sbvdef{lad5_kern_20_psnr}{19.99}
\sbvdef{lad5_kern_20_p1}{20.0}
\sbvdef{lad5_kern_20_gen}{1.46}
\sbvdef{lad5_kern_20_eqrho}{17}
\sbvdef{lad5_kern_20_eqx}{1.36}
\sbvdef{lad5_kern_20_rel}{0.93}
\sbvdef{lad5_mean_20_psnr}{20.06}
\sbvdef{lad5_mean_20_p1}{20.1}
\sbvdef{lad5_mean_20_gen}{1.46}
\sbvdef{lad5_mean_20_eqrho}{17}
\sbvdef{lad5_mean_20_eqx}{1.35}
\sbvdef{lad5_mean_20_rel}{0.93}
\sbvdef{lad5_base_20_psnr}{22.20}
\sbvdef{lad5_base_20_p1}{22.2}
\sbvdef{lad5_base_20_gen}{1.46}
\sbvdef{lad5_base_20_eqrho}{41}
\sbvdef{lad5_base_20_eqx}{1.14}
\sbvdef{lad5_base_20_rel}{0.78}
\sbvdef{lad5_ord_20_psnr}{23.66}
\sbvdef{lad5_ord_20_p1}{23.7}
\sbvdef{lad5_ord_20_gen}{1.44}
\sbvdef{lad5_ord_20_eqrho}{54}
\sbvdef{lad5_ord_20_eqx}{1.06}
\sbvdef{lad5_ord_20_rel}{0.74}
\sbvdef{lad5_rec_20_psnr}{24.53}
\sbvdef{lad5_rec_20_p1}{24.5}
\sbvdef{lad5_rec_20_gen}{1.44}
\sbvdef{lad5_rec_20_eqrho}{61}
\sbvdef{lad5_rec_20_eqx}{1.02}
\sbvdef{lad5_rec_20_rel}{0.71}
\sbvdef{ladv_g128_20_psnr}{19.90}
\sbvdef{ladv_ours_20_psnr}{19.87}
\sbvdef{lad14_base_10_psnr}{17.87}
\sbvdef{lad14_base_10_p1}{17.9}
\sbvdef{lad14_base_10_gen}{1.98}
\sbvdef{lad14_ord_10_psnr}{19.07}
\sbvdef{lad14_ord_10_p1}{19.1}
\sbvdef{lad14_ord_10_gen}{1.97}
\sbvdef{lad14_rec_10_psnr}{20.00}
\sbvdef{lad14_rec_10_p1}{20.0}
\sbvdef{lad14_rec_10_gen}{1.97}
\sbvdef{lad14_base_20_psnr}{19.65}
\sbvdef{lad14_base_20_p1}{19.6}
\sbvdef{lad14_base_20_gen}{1.86}
\sbvdef{lad14_ord_20_psnr}{20.65}
\sbvdef{lad14_ord_20_p1}{20.6}
\sbvdef{lad14_ord_20_gen}{1.85}
\sbvdef{lad14_rec_20_psnr}{21.30}
\sbvdef{lad14_rec_20_p1}{21.3}
\sbvdef{lad14_rec_20_gen}{1.86}
\sbvdef{lad10_base_10_psnr}{20.89}
\sbvdef{lad10_base_10_p1}{20.9}
\sbvdef{lad10_base_10_gen}{1.87}
\sbvdef{lad10_ord_10_psnr}{22.60}
\sbvdef{lad10_ord_10_p1}{22.6}
\sbvdef{lad10_ord_10_gen}{1.84}
\sbvdef{lad10_rec_10_psnr}{23.27}
\sbvdef{lad10_rec_10_p1}{23.3}
\sbvdef{lad10_rec_10_gen}{1.84}
\sbvdef{lad10_base_20_psnr}{22.55}
\sbvdef{lad10_base_20_p1}{22.6}
\sbvdef{lad10_base_20_gen}{1.73}
\sbvdef{lad10_ord_20_psnr}{24.51}
\sbvdef{lad10_ord_20_p1}{24.5}
\sbvdef{lad10_ord_20_gen}{1.71}
\sbvdef{lad10_rec_20_psnr}{25.36}
\sbvdef{lad10_rec_20_p1}{25.4}
\sbvdef{lad10_rec_20_gen}{1.71}
\sbvdef{pb50_dense_s}{686}
\sbvdef{pb50_sol_x}{1.55}
\sbvdef{pb50_ours_x}{1.98}
\sbvdef{pb8_sol_x}{1.52}
\sbvdef{pb8_base_x}{1.92}
\sbvdef{pb8_ours_x}{1.92}
\sbvdef{pb8_sol_psnr}{15.15}
\sbvdef{pb8_sol_p1}{15.2}
\sbvdef{pb8_base_psnr}{15.94}
\sbvdef{pb8_base_p1}{15.9}
\sbvdef{pb8_rec_psnr}{17.20}
\sbvdef{pb8_rec_p1}{17.2}
\sbvdef{st_x2}{1.48}
\sbvdef{st_e2e_x2}{1.35}
\sbvdef{st_psnr2}{19.6}
\sbvdef{st_x3}{2.00}
\sbvdef{st_e2e_x3}{2.40}
\sbvdef{st_psnr3}{17.8}
\sbvdef{st_x4}{2.49}
\sbvdef{st_e2e_x4}{2.95}
\sbvdef{st_psnr4}{14.3}
\sbvdef{st_base_x}{1.48}
\sbvdef{st_base_psnr}{18.8}
\sbvdef{st_rec_psnr}{19.6}
\sbvdef{st_psnr_floor}{23.8}
\sbvdef{prof_ear_kernel}{19.7}
\sbvdef{prof_ear_comp}{12.0}
\sbvdef{prof_ear_kmeans}{7.7}
\sbvdef{prof_ear_select}{4.4}
\sbvdef{prof_ear_perm}{1.4}
\sbvdef{prof_ear_copy}{3.7}
\sbvdef{prof_ear_move}{5.1}
\sbvdef{prof_ear_cat}{8.5}
\sbvdef{prof_ear_outside}{37.8}
\sbvdef{prof_ear_official}{29.2}
\sbvdef{prof_ear_total}{57.5}
\sbvdef{prof_ear_kmeans_pct}{26}
\sbvdef{prof_ear_qc}{200}
\sbvdef{prof_ear_kc}{1000}
\sbvdef{vb5_dense_avg}{79.2}
\sbvdef{vb5_dense_iq}{71.0}
\sbvdef{vb5_rec10_avg}{78.5}
\sbvdef{vb5_rec10_iq}{67.0}
\sbvdef{vb5_rec20_avg}{78.9}
\sbvdef{vb5_rec20_iq}{69.2}
\sbvdef{vb5_rec30_avg}{79.0}
\sbvdef{vb5_rec30_iq}{69.7}
\sbvdef{vb5_sol10_avg}{79.1}
\sbvdef{vb5_sol10_iq}{70.5}
\sbvdef{vb5_svgb10_avg}{78.3}
\sbvdef{vb5_svgb10_iq}{66.1}
\sbvdef{vb5_svgb20_avg}{78.6}
\sbvdef{vb5_svgb20_iq}{67.6}
\sbvdef{vb5_ear10_avg}{79.0}
\sbvdef{vb5_ear10_iq}{69.1}
\sbvdef{vb5_ear20_avg}{79.0}
\sbvdef{vb5_ear20_iq}{68.9}
\sbvdef{vb10_dense_avg}{81.6}
\sbvdef{vb10_dense_iq}{69.1}
\sbvdef{vb10_rec10_avg}{80.9}
\sbvdef{vb10_rec10_iq}{66.3}
\sbvdef{vb10_rec20_avg}{81.3}
\sbvdef{vb10_rec20_iq}{67.5}
\sbvdef{vb10_rec30_avg}{81.4}
\sbvdef{vb10_rec30_iq}{68.0}
\sbvdef{vb10_sol10_avg}{81.7}
\sbvdef{vb10_sol10_iq}{69.9}
\sbvdef{vb10_svgb10_avg}{80.6}
\sbvdef{vb10_svgb10_iq}{64.7}
\sbvdef{vb10_svgb20_avg}{80.9}
\sbvdef{vb10_svgb20_iq}{65.4}
\sbvdef{vb10_ear10_avg}{81.3}
\sbvdef{vb10_ear10_iq}{67.3}
\sbvdef{vb10_ear20_avg}{81.2}
\sbvdef{vb10_ear20_iq}{67.2}
\sbvdef{vb14_dense_avg}{82.5}
\sbvdef{vb14_dense_iq}{69.9}
\sbvdef{vb14_rec10_avg}{82.0}
\sbvdef{vb14_rec10_iq}{68.3}
\sbvdef{vb14_rec20_avg}{82.2}
\sbvdef{vb14_rec20_iq}{68.8}
\sbvdef{vb14_rec30_avg}{82.3}
\sbvdef{vb14_rec30_iq}{68.9}
\sbvdef{vb14_sol10_avg}{82.4}
\sbvdef{vb14_sol10_iq}{70.0}
\sbvdef{vb14_svgb10_avg}{81.2}
\sbvdef{vb14_svgb10_iq}{65.3}
\sbvdef{vb14_svgb20_avg}{81.6}
\sbvdef{vb14_svgb20_iq}{66.1}
\sbvdef{vb14_ear10_avg}{82.3}
\sbvdef{vb14_ear10_iq}{68.5}
\sbvdef{vb14_ear20_avg}{82.3}
\sbvdef{vb14_ear20_iq}{68.3}
\sbvdef{vb80_avg_maxdev}{0.8}
\sbvdef{vb_avg_maxdev}{1.4}
\sbvdef{vbst_dense_avg}{83.0}
\sbvdef{vbst_rec_avg}{80.1}
\sbvdef{vbst_engine_avg}{80.4}
\sbvdef{vbst_nvfp4_avg}{80.6}
\sbvdef{p8b_rec_p1}{18.5}
\sbvdef{p8b_rec_x}{1.81}
\sbvdef{p8b_ear_p1}{18.7}
\sbvdef{p8b_ear_x}{1.06}
\sbvdef{sch5_uniform_psnr}{23.66}
\sbvdef{sch5_uniform_x}{1.44}
\sbvdef{sch5_front_psnr}{24.53}
\sbvdef{sch5_front_x}{1.44}
\sbvdef{sch5_reversed_psnr}{23.11}
\sbvdef{sch5_reversed_x}{1.44}
\sbvdef{sch5_strong_psnr}{24.45}
\sbvdef{sch5_strong_x}{1.44}
\sbvdef{prf5_sol_ms}{6.6}
\sbvdef{prf5_prod_ms}{0.81}
\sbvdef{prf5_bsa_ms}{12.1}
\sbvdef{prf5_bsaopt_ms}{7.8}
\sbvdef{prf5_dense_ms}{24.2}
\sbvdef{prf5_bsaq_ms}{5.6}
\sbvdef{prf5_qpkg_ms}{3.90}
\sbvdef{prf5_qopt_ms}{1.31}
\sbvdef{stp5_dense_attn_pct}{56}
\sbvdef{stp5_sol_attn_pct}{31}
\sbvdef{stp5_dense_s}{2.6}
\sbvdef{stp5_sol_s}{1.6}
\sbvdef{mem5_dense}{68.3}
\sbvdef{mem5_sol}{71.5}
\sbvdef{mem5_diff}{3.2}
\sbvdef{prf10_sol_ms}{19.8}
\sbvdef{prf10_prod_ms}{1.56}
\sbvdef{prf10_bsa_ms}{30.4}
\sbvdef{prf10_bsaopt_ms}{22.2}
\sbvdef{prf10_dense_ms}{95.1}
\sbvdef{prf10_bsaq_ms}{10.7}
\sbvdef{prf10_qpkg_ms}{7.36}
\sbvdef{prf10_qopt_ms}{2.52}
\sbvdef{stp10_dense_attn_pct}{70}
\sbvdef{stp10_sol_attn_pct}{42}
\sbvdef{stp10_dense_s}{7.4}
\sbvdef{stp10_sol_s}{3.5}
\sbvdef{mem10_dense}{74.4}
\sbvdef{mem10_sol}{81.2}
\sbvdef{mem10_diff}{6.8}
\sbvdef{prf14_sol_ms}{40.6}
\sbvdef{prf14_prod_ms}{2.23}
\sbvdef{prf14_bsa_ms}{56.8}
\sbvdef{prf14_bsaopt_ms}{46.0}
\sbvdef{prf14_dense_ms}{219.4}
\sbvdef{prf14_bsaq_ms}{15.3}
\sbvdef{prf14_qpkg_ms}{10.47}
\sbvdef{prf14_qopt_ms}{3.59}
\sbvdef{stp14_dense_attn_pct}{77}
\sbvdef{stp14_sol_attn_pct}{49}
\sbvdef{stp14_dense_s}{14.0}
\sbvdef{stp14_sol_s}{5.8}
\sbvdef{mem14_dense}{79.6}
\sbvdef{mem14_sol}{90.1}
\sbvdef{mem14_diff}{10.5}

\sbvdef{ko_dense_ms}{24.3}
\sbvdef{ko_bf16page_ms}{4.9}
\sbvdef{wf_ops_ms}{13.5}
\sbvdef{wf_total_ms}{15.9}
\sbvdef{wf_ops_x}{5.5}
\sbvdef{wf_total_x}{6.5}
\sbvdef{ki_bf16_ms}{6.2}
\sbvdef{ki_fp8_ms}{2.5}
\sbvdef{xm_h_fp8_ms}{5.8}
\sbvdef{xm_h_ops_ms}{18.4}
\sbvdef{xm_h_ops_x}{3.1}
\sbvdef{xm_b_ops_x}{5.5}
\sbvdef{xm_kernel_speedup}{2.4}
\sbvdef{xm_ops_speedup}{1.4}
\sbvdef{xm_b_kmeans_ms}{7.7}
\sbvdef{xm_b_errest_ms}{3.8}
\sbvdef{xm_b_sortperm_ms}{2.0}
\sbvdef{xm_kmeans_speedup}{1.4}
\sbvdef{xm_errest_speedup}{1.0}
\sbvdef{xm_perm_speedup}{2.0}

\newcommand{\titlebreak}{\\}
\title{
\ourmethod{}: Unifying Attention Sparsification and Quantization\titlebreak for Efficient Video Generation
}

\author{%
\noindent\makebox[\textwidth][l]{\parbox{\textwidth}{%
\raggedright
\vspace{-5pt}
\fontsize{9.6pt}{18pt}\selectfont
Haopeng Li\textsuperscript{*}, ~ Jingyu Xin\textsuperscript{*}, ~ Jincheng Yu\textsuperscript{*}, ~ Junsong Chen, ~ Yitong Li, ~ Duomin Wang, ~ Ruihua Zhang
\\
\vspace{0.3em}
\textbf{\fontsize{9.6pt}{18pt}\selectfont
Zhiyu Cheng, ~ Zeke Xie, ~ Song Han, ~ Enze Xie
}
\\
\vspace{2.2mm}
{\normalsize NVIDIA\quad\textsuperscript{*}Equal contribution.}
\\
\vspace{2pt}
}}%
}

\begin{abstract}
\vspace{-10pt}
\revtwo{Diffusion Transformers are the foundation of video generation, yet their inference efficiency is bottlenecked by quadratic attention over long sequences. Attention sparsification and quantization are primary acceleration levers, yet naively combining them on frontier Blackwell GPUs (e.g., B300) fails to compound speedups: once block sparsity and 4-bit matmuls slash compute time, latency is dominated by softmax overhead and I/O-heavy per-block key smoothing, which is essential for preserving quantization accuracy. We observe that the token-to-block coarse scores required for per-block key smoothing match those of unselected-block centroid approximation. Building on this insight, \mbox{we present \textbf{\textcolor{nvidiagreen}{\textit{\ourmethod{}}}}}, an attention mechanism co-designing sparsification and 4-bit quantization. The core of \ourmethod{} is \mbox{\textbf{exact-or-approximate}} execution and \textbf{approximation as smoothing}. In one online-softmax pass, on-chip coarse scores partition key blocks into two paths: unselected blocks reuse them for centroid approximation, while selected blocks run 4-bit attention and fold them back as key-smoothing compensation for residual quantization with zero extra HBM I/O. Furthermore, to remove the softmax bottleneck, we convert attention scores directly into NVFP4 probabilities via subnormal-mapped encoding, bypassing slow special-function units with high fidelity. On NVIDIA B300, \mbox{\ourmethod{}} accelerates 10\,s MiniMax~H3 video generation at 80\% sparsity by \textbf{8.3$\times$} in attention and \textbf{1.62--2.05$\times$} end-to-end training-free. It also speeds up 2K video refinement by \textbf{3.32$\times$} and 4K image editing by \textbf{1.38$\times$} while preserving quality. Combined with Sol-Engine and W4A4 QAD, it accelerates 10\,s video generation by \textbf{4.69$\times$} (\textbf{13.3\,s}).}
    \newline
    \textbf{Links:}
    \href{https://github.com/NVlabs/Sana/tree/sol-engine/techniques/sparse_backends}{\textcolor{nvidiagreen}{GitHub Code}} |
    \href{https://nvlabs.github.io/Sana/Sol-Attn2/}{\textcolor{nvidiagreen}{Project Page}}
\end{abstract}

\begin{document}

\maketitle
\renewcommand{\titlebreak}{ }

\vspace{-5.5pt}

\begin{figure}[!h]
    \centering
    \input{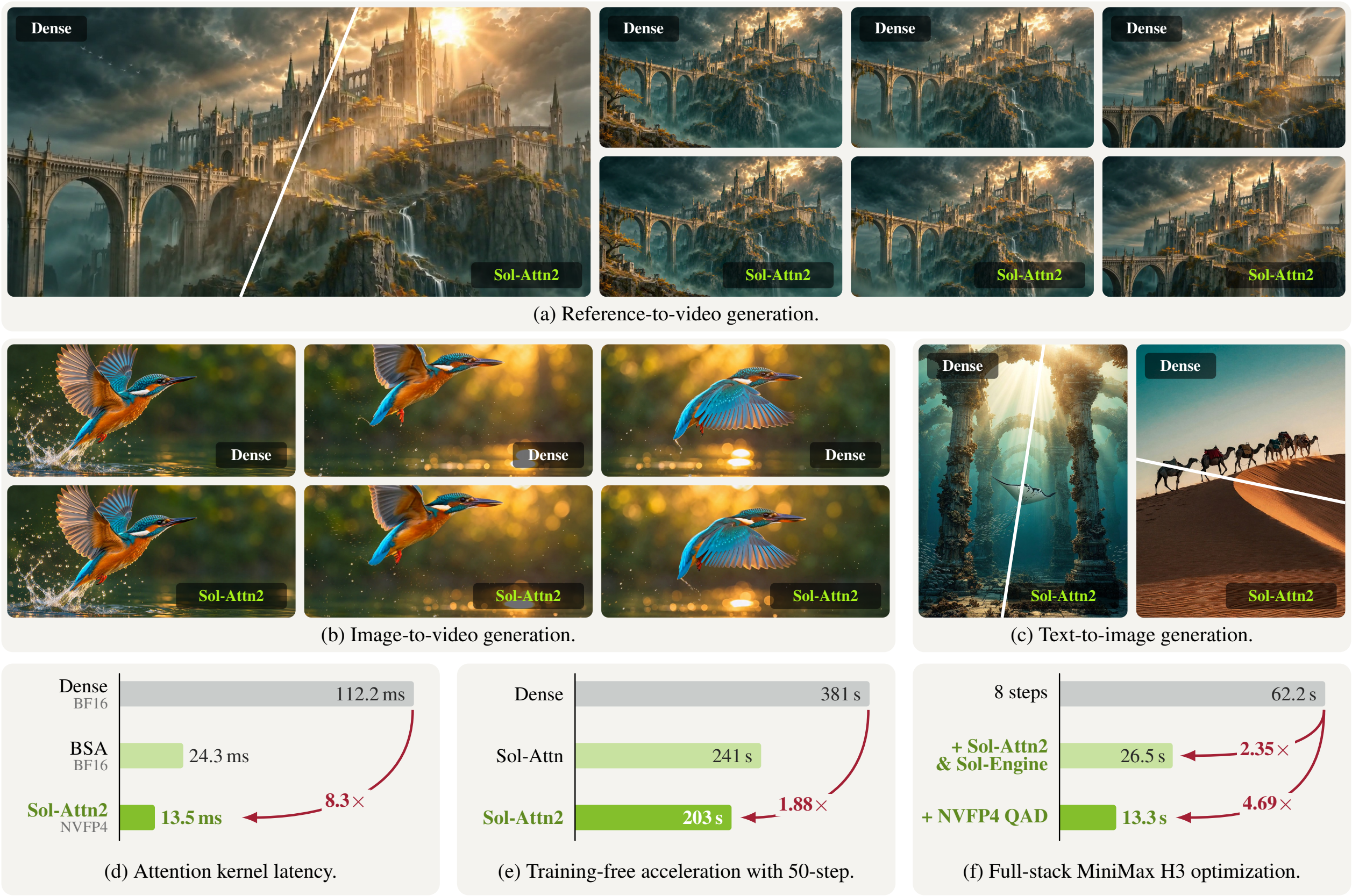}
    \vspace{-18.5pt}
    \caption{Quality and efficiency of \ourmethod{} on MiniMax~H3. (a)--(c)~\ourmethod{} accelerates diverse visual generation tasks (80\% sparsity, same prompt and seed). On 1$\times$ NVIDIA B300 (10\,s, 76.5K tokens): (d)~attention kernel latency at 80\% sparsity; (e)~training-free 50-step denoising and (f)~8-step full-stack optimization at 90\% sparsity.}
    \label{fig:title}
\end{figure}

\clearpage 
\section{Introduction}
\label{sec:intro}

\begin{revtwoblock}
Diffusion transformers (DiTs)~\cite{peebles2023dit} drive high-fidelity video generation~\cite{wan2025,kong2024hunyuanvideo,HaCohen2024LTXVideo,bai2026mainecoon}, where long token sequences make quadratic self-attention~\cite{vaswani2017attention} a dominant cost.
Block sparsity and low-bit quantization offer complementary ways to accelerate attention without retraining.
Block sparse attention~\cite{yang2025sparse,zhang2025spargeattn,xu2025xattention} computes attention only on selected key--value blocks while dropping the rest, and PISA~\cite{li2026pisa} and Sol-Attn~\cite{li2026solattn} extend this \emph{keep-or-drop} scheme into an \emph{exact-or-approximate} paradigm via centroid compensation.
In parallel, low-bit quantization~\cite{zhang2025sageattention,zhang2025sageattention2,zhang2025sageattention3,li2026vcattention} accelerates matrix multiplications on 8-bit or 4-bit tensor cores, often using key smoothing to suppress outliers and preserve accuracy.

However, naively combining block sparsity with 4-bit quantization on datacenter Blackwell GPUs such as NVIDIA B300 exposes two bottlenecks.
First, preserving 4-bit accuracy relies on per-block key centering, which shifts each block's scores by a distinct bias; computing and staging these biases in a separate dense pass adds heavy HBM traffic even at high sparsity.
Second, once sparsity and 4-bit tensor cores shrink matrix-multiplication time, softmax exponentials on slow special-function units (SFUs) become a primary latency bottleneck, which naturally raises a central question:\linebreak
\textit{Can we co-design attention sparsification and 4-bit quantization to push the speed limit of video generation?}

To address these challenges, we present \textcolor{nvidiagreen}{\textit{\ourmethod{}}}, a training-free attention mechanism built on exact-or-approximate execution and 4-bit quantization through three key components:

\textbf{Approximation as Smoothing.}
We show that each query's score with a key-block centroid, used during routing to approximate unselected blocks, equals the per-block key-smoothing bias on selected blocks.
Reusing these on-chip scores enables 4-bit residual key quantization without extra HBM traffic for compensation scores.

\textbf{Sol-Exp for NVFP4 Softmax.}
We bypass slow SFU exponentials by exploiting the roughly exponential growth of decoded FP4 values with their 4-bit codes, predicting each weight code from its attention score via one multiply-add.
An FP8 subnormal conversion emits the 4-bit code directly without FP16 staging.
Folding each block's smoothing bias into the 16-key group micro-scale and prediction intercept further eliminates separate per-key bias additions.

\textbf{Full-Stack Blackwell Acceleration.}
We build architecture-specific kernels spanning datacenter, workstation, and consumer Blackwell GPUs, fusing routing, approximation, and 4-bit attention in one forward pass.
We further support backward propagation for quantization-aware distillation (QAD) and integrate \ourmethod{} into Sol-Engine.

Extensive experiments validate \ourmethod{}. At 64K tokens on Blackwell GPUs, it accelerates attention over FlashAttention-4~\cite{zadouri2026flashattention} by 10.9$\times$ on B300, 12.1$\times$ on RTX~PRO~6000, and 18.1$\times$ on RTX~5090 at 80\% sparsity.
On B300, it delivers 1.62--2.05$\times$ end-to-end speedup on 10\,s MiniMax~H3 video with negligible quality drop, while achieving 3.32$\times$ on 2K video refinement and 1.38$\times$ on 4K image editing.
Furthermore, paired with Sol-Engine after W4A4 QAD, it cuts 8-step 10\,s video latency on one B300 to 13.3\,s, achieving a 4.69$\times$ speedup over dense attention.
\end{revtwoblock}

\section{Related Work}
\label{sec:related}

\begin{revtwoblock}
\vspace{-4pt}
\paragraph{Block Sparse, Approximate, and Scheduled Attention.}
Training-free sparse attention speeds up video DiTs by attending only to selected key--value blocks via structured patterns~\cite{xi2025sparse} or runtime routing~\cite{zhang2025spargeattn,xu2025xattention,yang2025sparse}.
To mitigate pruning errors, PISA~\cite{li2026pisa} introduced exact-or-approximate centroid compensation and Sol-Attn~\cite{li2026solattn} fused routing and approximation into one pass.
Recent work further explores semantic grouping~\cite{kitaev2020reformer,yang2025sparse,chen2026mcsparse,nordenram2026clusterattention}, step-wise schedules~\cite{dai2026gsrs,wu2026pocoattn}, error-guided or hierarchical routing~\cite{zhou2026svgear,miao2026nova,fan2026sol3}, and decoupled compensation~\cite{li2026decoupattn}.

\vspace{-3pt}
\paragraph{Low-Precision Attention and Outlier Smoothing.}
Building on IO-aware attention~\cite{dao2022flashattention,shah2024flashattention3,zadouri2026flashattention}, SageAttention~\cite{zhang2025sageattention,zhang2025sageattention2,zhang2025sageattention3} progressed from INT8/FP8 to NVFP4 matrix multiplications with global key and per-block query smoothing.
FlashInfer~\cite{ye2025flashinfer} recovers 4-bit accuracy via three-product two-level residual query--key quantization, and TriTile~\cite{kim2026tritile} builds on this scheme for important blocks while approximating the rest.
VC-Attention~\cite{li2026vcattention} smooths value clusters and DeCo-Attention~\cite{he2026decoattention} adds principal-direction channels.
Instead of extra residual products or standalone smoothing, \ourmethod{} reuses each query's key-centroid scores from routing as per-block smoothing biases on selected blocks.

\vspace{-3pt}
\paragraph{Softmax Acceleration in Low-Bit Attention.}
To address the softmax SFU bottleneck on datacenter Blackwell GPUs, FlashAttention-4~\cite{zadouri2026flashattention} approximates part of the exponentials with polynomials; Direct-P~\cite{hu2026directp} maps scores to MXFP4 via an affine classifier and selective exponentials.
Both VC-Attention's ExpCast-FP4~\cite{li2026vcattention} and DeCo-Attention's refined I-ExpCast~\cite{he2026decoattention} stage intermediate FP16 weights before rounding to NVFP4.
Sol-Exp emits NVFP4 codes via FP8 subnormal conversion without FP16 and folds smoothing biases into group scales and intercepts.
\end{revtwoblock}

\section{Preliminaries}
\label{sec:prelim}
\vspace{-2pt}

\begin{revtwoblock}
\setlength{\abovedisplayskip}{8pt plus 1pt minus 0.5pt}
\setlength{\belowdisplayskip}{8pt plus 1pt minus 0.5pt}
\setlength{\abovedisplayshortskip}{8pt plus 1pt minus 0.5pt}
\setlength{\belowdisplayshortskip}{8pt plus 1pt minus 0.5pt}
\paragraph{Block Sparse Attention.}
Given query, key, and value matrices $\boldsymbol{Q},\boldsymbol{K},\boldsymbol{V}\in\mathbb{R}^{L\times d}$, where $L$ is the sequence length and $d$ is the head dimension, we partition $\boldsymbol{Q}$ into query blocks $\boldsymbol{Q}_i\in\mathbb{R}^{B_q\times d}$ of size $B_q$ and $\boldsymbol{K},\boldsymbol{V}$ into $N$ key--value blocks $\boldsymbol{K}_j,\boldsymbol{V}_j\in\mathbb{R}^{B_k\times d}$ of size $B_k$.
For query block $i$, let $\mathcal{S}_i$ and $\mathcal{U}_i:=\{1,\dots,N\}\setminus\mathcal{S}_i$ denote the selected and unselected key-block index sets.
Block sparse attention~\cite{yang2025sparse,zhang2025spargeattn,xu2025xattention} attends only to $\mathcal{S}_i$ and drops $\mathcal{U}_i$, as shown in Figure~\ref{fig:motivation}(a).

\vspace{-8pt}
\paragraph{Sol-Attn with Exact-or-Approximate Execution.}
To retain unselected blocks, Sol-Attn~\cite{li2026solattn} uses pooled keys $\bar{\boldsymbol{K}}_j:=\operatorname{Mean}(\boldsymbol{K}_j)$ and values $\bar{\boldsymbol{V}}_j:=\operatorname{Mean}(\boldsymbol{V}_j)\in\mathbb{R}^{1\times d}$ to compute $\boldsymbol{O}_i\in\mathbb{R}^{B_q\times d}$ (omitting the scale term):
\begin{equation}
    \boldsymbol{O}_i \;=\;
    \operatorname{Softmax}\!\Big(
        \big[\,\underbrace{\vphantom{\hlC{\boldsymbol{Q}_i\bar{\boldsymbol{K}}_{\mathcal{U}_i}^\top}}\boldsymbol{Q}_i\boldsymbol{K}_{\mathcal{S}_i}^\top}_{\text{Exact}},\;\underbrace{\hlC{\boldsymbol{Q}_i\bar{\boldsymbol{K}}_{\mathcal{U}_i}^\top} + \log B_k}_{\text{Approx.}}\,\big]
    \Big)
    \begin{bmatrix}
        \boldsymbol{V}_{\mathcal{S}_i} \\
        \bar{\boldsymbol{V}}_{\mathcal{U}_i}
    \end{bmatrix},
    \label{eq:solattn_prelim}
\end{equation}
where $\boldsymbol{K}_{\mathcal{S}_i},\boldsymbol{V}_{\mathcal{S}_i}$ and $\bar{\boldsymbol{K}}_{\mathcal{U}_i},\bar{\boldsymbol{V}}_{\mathcal{U}_i}$ stack selected and pooled tokens, with $+\log B_k$ scaling each pooled block by $B_k$.
With pooled queries $\bar{\boldsymbol{Q}}_i:=\operatorname{Mean}(\boldsymbol{Q}_i)\in\mathbb{R}^{1\times d}$, the routing score $\widehat{s}_{ij}$ averages the token-to-block scores over queries:
\begin{equation}
    \widehat{s}_{ij}:=\bar{\boldsymbol{Q}}_i\bar{\boldsymbol{K}}_j^\top=\operatorname{Mean}(\tilde{\boldsymbol{S}}_{ij})\in\mathbb{R},
    \qquad\text{where}\quad
    \tilde{\boldsymbol{S}}_{ij}:=\boldsymbol{Q}_i\bar{\boldsymbol{K}}_j^\top\in\mathbb{R}^{B_q\times 1}.
    \label{eq:coarse_routing_prelim}
\end{equation}
Given cutoff $\beta>0$, it selects $\mathcal{S}_i=\{j:\widehat{s}_{ij}>\tau_i\}$ with $\tau_i:=\mu_i+\beta\sigma_i$, where $\mu_i,\sigma_i$ are row $i$'s score mean and standard deviation from pooled-key moments without materializing the proxy map.
This fuses routing, approximation, and exact attention into one online-softmax pass. Since skipping pooled-key columns hurts hardware efficiency, kernels compute all $\tilde{\boldsymbol{S}}_{ij}$ densely and mask out selected blocks $j\in\mathcal{S}_i$ handled by the exact branch, as shown in Figure~\ref{fig:motivation}(b).

\begin{figure}[t]
    \centering
    \input{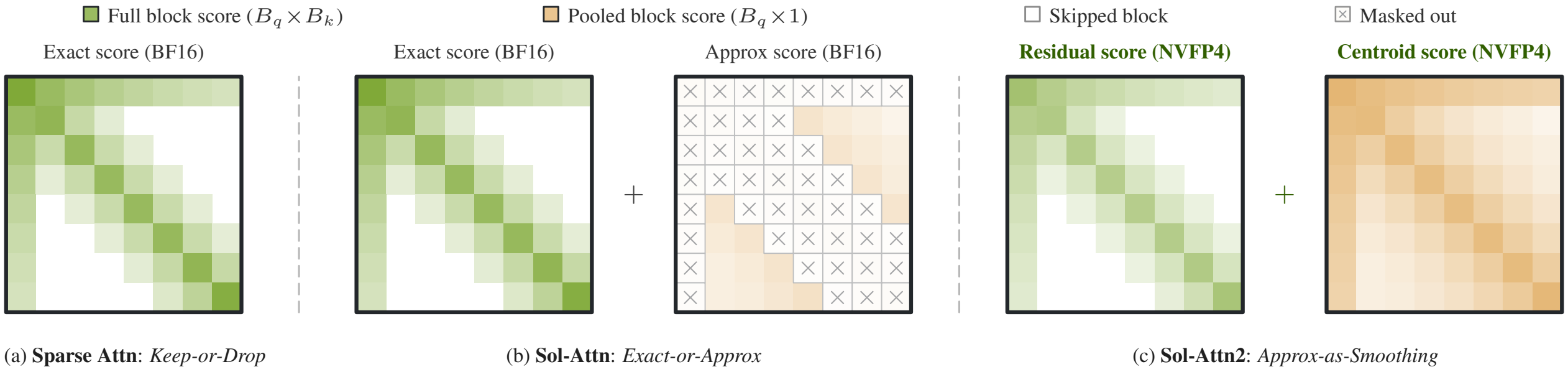}
    \vspace{-14pt}
    \caption{\revtwo{\textbf{Paradigm comparison.} (a)~Sparse attention skips unselected blocks. (b)~Sol-Attn computes token-to-block scores for all blocks but masks them out on selected blocks. (c)~\ourmethod{} retains these scores as smoothing offsets.}}
    \label{fig:motivation}
\end{figure}

\vspace{-8pt}
\paragraph{Quantized Attention and Key Smoothing.}
Low-bit attention applies a dynamic quantizer $\psi(\cdot)$ to $\boldsymbol{Q},\boldsymbol{K},\boldsymbol{V}$ and attention weights to perform 8-bit or 4-bit matrix multiplications, where channel-wise key outliers degrade accuracy~\cite{zhang2025sageattention,zhang2025sageattention2,zhang2025sageattention3}.
To suppress outliers locally, \emph{per-block key smoothing} subtracts each pooled key $\bar{\boldsymbol{K}}_j$ and quantizes the residual $\Delta\boldsymbol{K}_j:=\boldsymbol{K}_j-\bar{\boldsymbol{K}}_j\in\mathbb{R}^{B_k\times d}$.
Unlike a global mean shift, the per-block offset $\boldsymbol{Q}_i\bar{\boldsymbol{K}}_j^\top$ varies across key blocks $j$ and is not canceled by softmax, so the block score $\widehat{\boldsymbol{S}}_{ij}\in\mathbb{R}^{B_q\times B_k}$ must restore it:
\begin{equation}
    \widehat{\boldsymbol{S}}_{ij}
    \;=\;
    \psi(\boldsymbol{Q}_i)\psi(\Delta\boldsymbol{K}_j)^\top + \hlC{\boldsymbol{Q}_i\bar{\boldsymbol{K}}_j^\top},
    \label{eq:block_smooth_prelim}
\end{equation}
where low-bit matrix multiplication produces the residual scores and each query's offset is broadcast across all $B_k$ keys. Computing and storing these offsets separately costs extra dot products and HBM traffic.

\vspace{-8pt}
\paragraph{Key Insight.}
For each query, the token-to-block score $\smash{\tilde{\boldsymbol{S}}_{ij}{=}\boldsymbol{Q}_i\bar{\boldsymbol{K}}_j^\top}$ is the \textit{mean score over a block's keys}: Eq.~\eqref{eq:solattn_prelim} uses this mean to approximate a block, while Eq.~\eqref{eq:block_smooth_prelim} restores it after centering keys for quantization.
\end{revtwoblock}

\section{Methodology}
\label{sec:method}

\begin{revtwoblock}
In \ourmethod{}, \textit{Approximation as Smoothing} uses token-to-block scores as approximations for unselected blocks and as offsets for residual scores on selected blocks, as shown in Figure~\ref{fig:motivation}(c). \textit{Sol-Exp} maps attention scores directly to NVFP4 attention weights, folding in these offsets without a separate addition per key.
\end{revtwoblock}

\newpage
\subsection{\revtwo{Approximation as Smoothing: Unified 4-Bit Sparse Attention}}
\label{sec:aas}
\label{sec:operator}

\begin{revtwoblock}
\setlength{\abovedisplayskip}{10.5pt plus 1pt minus 0.5pt}
\setlength{\belowdisplayskip}{10.5pt plus 1pt minus 0.5pt}
\setlength{\abovedisplayshortskip}{10.5pt plus 1pt minus 0.5pt}
\setlength{\belowdisplayshortskip}{10.5pt plus 1pt minus 0.5pt}
\paragraph{Key Centering via Quantized Centroids.}
As shown in Figure~\ref{fig:overview}(a), \ourmethod{} quantizes each block's pooled key to $\tilde{\boldsymbol{K}}_j$ and subtracts it from $\boldsymbol{K}_j$ to form centered per-key residuals for 4-bit scoring:
\begin{equation}
    \tilde{\boldsymbol{K}}_j := \psi\big(\operatorname{Mean}(\boldsymbol{K}_j)\big)\in\mathbb{R}^{1\times d},
    \qquad
    \Delta\boldsymbol{K}_j := \boldsymbol{K}_j - \tilde{\boldsymbol{K}}_j\in\mathbb{R}^{B_k\times d}.
    \label{eq:key_decomp}
\end{equation}
Centering each block removes its shared offset and shrinks residuals for 4-bit quantization.
Subtracting the quantized centroid absorbs its rounding error into $\Delta\boldsymbol{K}_j$, keeping $\tilde{\boldsymbol{K}}_j+\Delta\boldsymbol{K}_j=\boldsymbol{K}_j$ exact before residual quantization.

\paragraph{Dual-Purpose Token-to-Block Scores.}
Following the threshold rule of Sec.~\ref{sec:prelim}, routing compares pooled queries against the quantized key centroids $\tilde{\boldsymbol{K}}_j$ to partition blocks into $\mathcal{S}_i$ and $\mathcal{U}_i$ using $\tau_i$.
On the same centroids, \mbox{\ourmethod{}} computes token-to-block scores $\tilde{\boldsymbol{S}}_{ij}:=\psi(\boldsymbol{Q}_i)\tilde{\boldsymbol{K}}_j^\top\in\mathbb{R}^{B_q\times 1}$ via 4-bit matrix multiplication.
As illustrated in \mbox{Figure~\ref{fig:overview}(c)}, unselected blocks use $\tilde{\boldsymbol{S}}_{ij}$ for approximation, while selected blocks compute residual scores $\Delta\boldsymbol{S}_{ij}:=\psi(\boldsymbol{Q}_i)\psi(\Delta\boldsymbol{K}_j)^\top\in\mathbb{R}^{B_q\times B_k}$ via 4-bit matrix multiplication and add $\tilde{\boldsymbol{S}}_{ij}$ back as the per-block smoothing offset:
\begin{equation}
    \widehat{\boldsymbol{S}}_{ij}
    \;=\;
    \begin{cases}
        \hlC{\tilde{\boldsymbol{S}}_{ij}},
        & j\in\mathcal{U}_i \quad\text{for approximation},\\[4pt]
        \hlC{\tilde{\boldsymbol{S}}_{ij}} + \hlR{\Delta\boldsymbol{S}_{ij}},
        & j\in\mathcal{S}_i \quad\text{for key smoothing}.
    \end{cases}
    \label{eq:aas}
\end{equation}
Each unselected block $j\in\mathcal{U}_i$ contributes one score per query, while for $j\in\mathcal{S}_i$, $\tilde{\boldsymbol{S}}_{ij}$ broadcasts across all $B_k$ keys.
Reusing these on-chip scores serves both approximation and smoothing without extra dot products or HBM staging.

\newlength{\figglyphheight}
\DeclareRobustCommand{\figKeyTileIcon}{%
    \begingroup\settoheight{\figglyphheight}{H}%
    \tikz[baseline=0pt,x=0.56\figglyphheight,y=0.92\figglyphheight,line join=round]{%
        \path[fill=eqKey!88] (0,0) rectangle (4,1);
        \draw[black!70,line width=0.32pt] (1,0)--(1,1) (2,0)--(2,1) (3,0)--(3,1);
        \draw[black!85,line width=0.45pt] (0,0) rectangle (4,1);
    }\endgroup%
}
\DeclareRobustCommand{\figPooledKeyIcon}{%
    \begingroup\settoheight{\figglyphheight}{H}%
    \tikz[baseline=0pt,x=0.56\figglyphheight,y=0.92\figglyphheight,line join=round]{%
        \path[fill=eqPool!92,draw=black!85,line width=0.45pt] (0,0) rectangle (1,1);
    }\endgroup%
}
\DeclareRobustCommand{\figPoolTileIcon}{%
    \begingroup\settoheight{\figglyphheight}{H}%
    \tikz[baseline=0pt,x=0.56\figglyphheight,y=0.92\figglyphheight,line join=round]{%
        \path[fill=eqPool!92] (0,0) rectangle (3,1);
        \draw[black!70,line width=0.32pt] (1,0)--(1,1) (2,0)--(2,1);
        \draw[black!85,line width=0.45pt] (0,0) rectangle (3,1);
    }\endgroup%
}
\DeclareRobustCommand{\figQPoolKeyIcon}{%
    \begingroup\settoheight{\figglyphheight}{H}%
    \tikz[baseline=0pt,x=0.56\figglyphheight,y=0.92\figglyphheight,line join=round]{%
        \path[fill=eqPool!92] (0,0) rectangle (1,1);
        \begin{scope}\clip (0,0) rectangle (1,1);
            \foreach \d in {-1.2,-0.5,0.2,0.9}{\draw[black!55,line width=0.30pt] (\d,0)--++(1.6,1.0);}
        \end{scope}
        \draw[black!85,line width=0.45pt] (0,0) rectangle (1,1);
    }\endgroup%
}
\DeclareRobustCommand{\figQPoolTileIcon}{%
    \begingroup\settoheight{\figglyphheight}{H}%
    \tikz[baseline=0pt,x=0.56\figglyphheight,y=0.92\figglyphheight,line join=round]{%
        \path[fill=eqPool!92] (0,0) rectangle (3,1);
        \begin{scope}\clip (0,0) rectangle (3,1);
            \foreach \d in {-1.4,-0.6,0.2,1.0,1.8,2.6}{\draw[black!55,line width=0.30pt] (\d,0)--++(1.6,1.0);}
        \end{scope}
        \draw[black!70,line width=0.32pt] (1,0)--(1,1) (2,0)--(2,1);
        \draw[black!85,line width=0.45pt] (0,0) rectangle (3,1);
    }\endgroup%
}
\DeclareRobustCommand{\figQKeyTileIcon}{%
    \begingroup\settoheight{\figglyphheight}{H}%
    \tikz[baseline=0pt,x=0.56\figglyphheight,y=0.92\figglyphheight,line join=round]{%
        \path[fill=eqKey!88] (0,0) rectangle (4,1);
        \begin{scope}\clip (0,0) rectangle (4,1);
            \foreach \d in {-1.4,-0.6,0.2,1.0,1.8,2.6,3.4}{\draw[black!55,line width=0.30pt] (\d,0)--++(1.6,1.0);}
        \end{scope}
        \draw[black!70,line width=0.32pt] (1,0)--(1,1) (2,0)--(2,1) (3,0)--(3,1);
        \draw[black!85,line width=0.45pt] (0,0) rectangle (4,1);
    }\endgroup%
}
\DeclareRobustCommand{\figCoarseScoreIcon}{%
    \begingroup\settoheight{\figglyphheight}{H}%
    \tikz[baseline=0pt,x=0.86\figglyphheight,y=0.86\figglyphheight,line join=round]{%
        \path[fill=eqCoarse!58,draw=black!85,line width=0.45pt] (0,0) rectangle (1,1);
    }\endgroup%
}
\DeclareRobustCommand{\figResScoreIcon}{%
    \begingroup\settoheight{\figglyphheight}{H}%
    \tikz[baseline=0pt,x=0.86\figglyphheight,y=0.86\figglyphheight,line join=round]{%
        \path[fill=eqRes!54,draw=black!85,line width=0.45pt] (0,0) rectangle (1,1);
    }\endgroup%
}
\begin{figure}[t]
    \centering
    \input{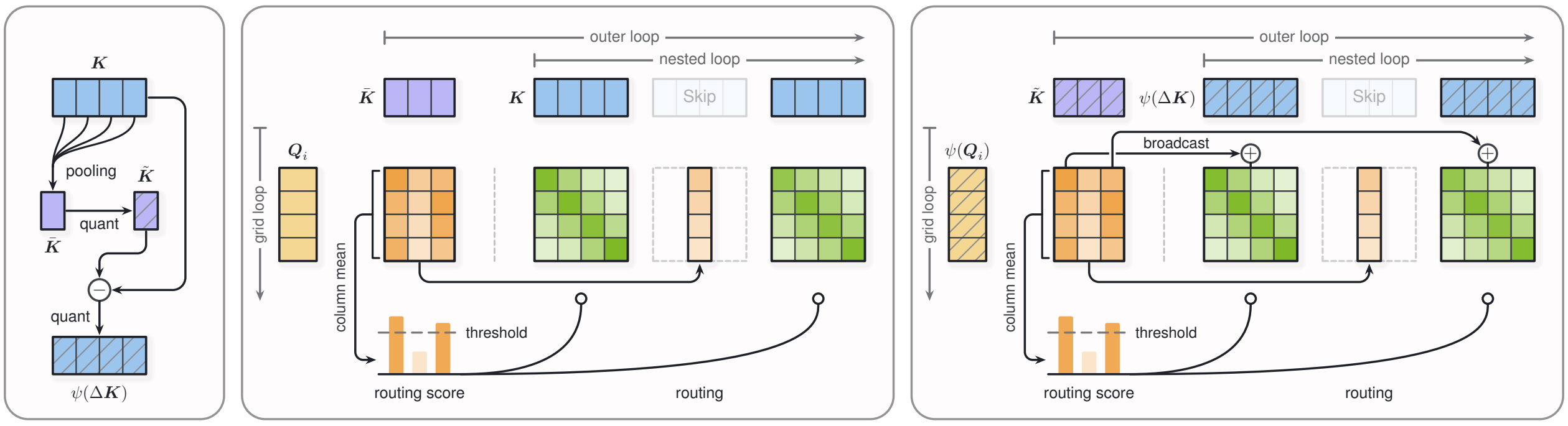}
    \vspace{-12pt}
    \caption[\ourmethod{} execution pipeline.]{\textbf{\ourmethod{} execution pipeline.} \revtwo{\textbf{(a)~Key centering}: each BF16 key tile~\figKeyTileIcon{} averages into a pooled key~\figPooledKeyIcon{}, quantized to a 4-bit pooled key~\figQPoolKeyIcon{} (hatched) and subtracted for a 4-bit residual tile~\figQKeyTileIcon{}. \textbf{(b)~Sol-Attn}: the outer loop maps pooled-key tiles~\figPoolTileIcon{} to token-to-block scores~\figCoarseScoreIcon{} for routing and approximation. Selected blocks compute token-level scores~\figResScoreIcon{}. \textbf{(c)~\ourmethod{}}: both loops use 4-bit pooled-key~\figQPoolTileIcon{} and residual tiles, broadcasting offsets onto residual scores.}}
    \label{fig:overview}
    \vspace{-5pt}
\end{figure}

\setlength{\abovedisplayskip}{10.5pt plus 1pt minus 0.5pt}
\setlength{\belowdisplayskip}{10.5pt plus 1pt minus 0.5pt}
\setlength{\abovedisplayshortskip}{10.5pt plus 1pt minus 0.5pt}
\setlength{\belowdisplayshortskip}{10.5pt plus 1pt minus 0.5pt}
\paragraph{Single-Pass Softmax Formulation.}
Substituting Eq.~\eqref{eq:aas} into Eq.~\eqref{eq:solattn_prelim} normalizes both score branches in Figure~\ref{fig:overview}(c) within one online-softmax pass.
Writing the quantized value centroid as $\tilde{\boldsymbol{V}}_j:=\psi(\bar{\boldsymbol{V}}_j)\in\mathbb{R}^{1\times d}$ and omitting the shared row-max shift, \ourmethod{} computes the attention output block $\widehat{\boldsymbol{O}}_i\in\mathbb{R}^{B_q\times d}$ jointly over $\mathcal{U}_i$ and $\mathcal{S}_i$ as
\begin{equation}
    \widehat{\boldsymbol{O}}_i
    \;=\;
    \frac{
        \displaystyle
        \sum\nolimits_{j\in\mathcal{U}_i} \psi\big(\exp(\hlC{\tilde{\boldsymbol{S}}_{ij}}+\log B_k)\big)\,\tilde{\boldsymbol{V}}_j
        \;+\;
        \sum\nolimits_{j\in\mathcal{S}_i} \psi\big(\exp(\hlC{\tilde{\boldsymbol{S}}_{ij}}+\hlR{\Delta\boldsymbol{S}_{ij}})\big)\,\psi(\boldsymbol{V}_j)
    }{
        \displaystyle
        \sum\nolimits_{j\in\mathcal{U}_i} \psi\big(\exp(\hlC{\tilde{\boldsymbol{S}}_{ij}}+\log B_k)\big)
        \;+\;
        \sum\nolimits_{j\in\mathcal{S}_i} \operatorname{RowSum}\!\Big[\psi\big(\exp(\hlC{\tilde{\boldsymbol{S}}_{ij}}+\hlR{\Delta\boldsymbol{S}_{ij}})\big)\Big]
    },
    \label{eq:operator}
\end{equation}
where $\operatorname{RowSum}[\cdot]$ sums along the key dimension and short tail blocks replace $B_k$ with their actual length.
When $\Delta\boldsymbol{S}_{ij}=\boldsymbol{0}$, both branches yield identical contributions before quantization since $\exp(\tilde{\boldsymbol{S}}_{ij}+\log B_k)=B_k\exp(\tilde{\boldsymbol{S}}_{ij})$ and $\boldsymbol{V}_j$ averages to $\bar{\boldsymbol{V}}_j$.
Reusing the same 4-bit weights in numerator and denominator preserves exact normalization.
Two costly operations remain in Eq.~\eqref{eq:operator}: each score must be exponentiated and quantized, and each selected block requires adding the smoothing offset $\tilde{\boldsymbol{S}}_{ij}$ to every residual score.
Sec.~\ref{sec:expcast4} resolves both with \textit{Sol-Exp}, folding these offsets into a direct mapping from scores to NVFP4 weights.
\end{revtwoblock}

\newpage
\subsection{\revtwo{Sol-Exp: Direct NVFP4 Softmax}}
\label{sec:expcast4}

\begin{revtwoblock}
\setlength{\abovedisplayskip}{8.5pt plus 2pt minus 1pt}
\setlength{\belowdisplayskip}{8.5pt plus 2pt minus 1pt}
\setlength{\abovedisplayshortskip}{8.5pt plus 2pt minus 1pt}
\setlength{\belowdisplayshortskip}{8.5pt plus 2pt minus 1pt}
To execute Eq.~\eqref{eq:operator} in NVFP4, each query row partitions weights $e^{s_n}$ along the key dimension into $16$-key groups $g$, each sharing one FP8 scale. Since non-negative E2M1 FP4 spans $[0,6]$ while row weights vary widely, we write $z_n=s_n\log_2 e$ and factor out each group peak $m_g=\max_{t\in g}z_t$ into a shared FP8 scale and an intra-group FP4 target:
\begin{equation}
    e^{s_n}=2^{z_n}=\big(6^{-1}\cdot 2^{m_g}\big)\cdot\big(6\cdot 2^{z_n-m_g}\big).
    \label{eq:nvfp4_factor}
\end{equation}
Evaluating these exponentials in high precision on slow special-function units (SFUs) bottlenecks the kernel, yet $4$-bit casting immediately discards that precision. We propose \textbf{Sol-Exp}: since floating-point values grow roughly exponentially with their codes, it maps logits directly to both factors without SFUs and folds in $\tilde{\boldsymbol{S}}_{ij}$.

\begin{figure}[t]
    \centering
    \captionsetup{aboveskip=6pt,belowskip=0pt}
    \resizebox{\linewidth}{!}{\begingroup
\definecolor{solGrid}{HTML}{D3D5D4}%
\definecolor{solGray}{HTML}{C2C5C4}%
\definecolor{preAttnGray}{HTML}{8E9492}%
\definecolor{solMuted}{HTML}{5E6365}%
\definecolor{solSlate}{HTML}{6B7280}%
\definecolor{solCharcoal}{HTML}{3D4245}%
\definecolor{solDarkGreen}{HTML}{315F00}%
\definecolor{solGreen}{HTML}{76B900}%
\definecolor{solGreenBar}{HTML}{84BF2C}%
\definecolor{solRed}{HTML}{C83737}%
\begin{tikzpicture}[line cap=round, line join=round]

\foreach \v in {1, 2, 3, 4, 5, 6} {
    \pgfmathsetmacro{\yg}{1.14 + \v*0.36923}
    \draw[solGrid, densely dashed, line width=0.38pt] (0.78, \yg) -- (5.02, \yg);
}

\foreach \v/\lbl in {0/0, 1/1, 2/2, 3/3, 4/4, 5/5, 6/6} {
    \pgfmathsetmacro{\yt}{1.14 + \v*0.36923}
    \draw[black!72, line width=0.48pt] (0.71, \yt) -- (0.78, \yt);
    \node[anchor=east, font=\fontsize{6.8}{7.5}\selectfont, text=black!76]
        at (0.65, \yt) {\lbl};
}
\node[anchor=center, rotate=90, font=\bfseries\fontsize{7.0}{7.7}\selectfont, text=black!86]
    at (0.20, 2.34) {E2M1 value};

\foreach \k/\v/\fillcol/\hatchflag in {%
    0/0.06/black!18/0,%
    1/0.50/black!15/1,%
    2/1.00/black!18/0,%
    3/1.50/solGreen!85/0,%
    4/2.00/black!18/0,%
    5/3.00/solGreen!85/0,%
    6/4.00/black!18/0,%
    7/6.00/solGreen!85/0%
} {
    \pgfmathsetmacro{\xc}{1.09 + \k*0.5171}
    \pgfmathsetmacro{\ytop}{1.14 + \v*0.36923}
    \path[fill=\fillcol, rounded corners=0.6pt]
        (\xc-0.155, 1.14) rectangle (\xc+0.155, \ytop);
    \ifnum\hatchflag=1
        \begin{scope}
            \clip[rounded corners=0.6pt] (\xc-0.155, 1.14) rectangle (\xc+0.155, \ytop);
            \foreach \hx in {-0.28, -0.20, -0.12, -0.04, 0.04, 0.12} {
                \draw[black!38, line width=0.40pt] (\xc+\hx, 1.12) -- (\xc+\hx+0.24, 1.36);
            }
        \end{scope}
    \fi
    \node[anchor=north, font=\fontsize{6.8}{7.5}\selectfont, text=black!80]
        at (\xc, 1.05) {\k};
}

\draw[black!78, line width=0.52pt] (0.78, 1.14) rectangle (5.02, 3.54);

\node[anchor=center, font=\fontsize{7.0}{7.7}\selectfont, text=black!82]
    at (2.90, 0.58) {FP4 code $c$};
\node[anchor=center, font=\fontsize{7.4}{8.1}\selectfont, text=black!90]
    at (2.90, -0.02) {\textbf{(a)} Exponential growth of E2M1};

\foreach \k in {0, 1, 3, 5, 7} {
    \pgfmathsetmacro{\yy}{1.28 + \k*0.302857}
    \draw[black!72, line width=0.48pt] (6.19, \yy) -- (6.26, \yy);
    \node[anchor=east, font=\fontsize{6.8}{7.5}\selectfont, text=black!76]
        at (6.13, \yy) {\k};
}
\node[anchor=center, rotate=90, font=\bfseries\fontsize{7.0}{7.7}\selectfont, text=black!86]
    at (5.64, 2.34) {FP4 code index};

\foreach \d in {-5, -4, -3, -2, -1, 0} {
    \pgfmathsetmacro{\xt}{6.26 + (\d + 5)*0.86}
    \draw[black!72, line width=0.48pt] (\xt, 1.07) -- (\xt, 1.14);
    \node[anchor=north, font=\fontsize{6.8}{7.5}\selectfont, text=black!78]
        at (\xt, 1.04) {$\d$};
}

\draw[black!38, densely dotted, line width=0.55pt] (6.26, 1.43143) -- (10.56, 1.43143);

\draw[solRed, line width=1.18pt]
    (6.26000,1.28000) -- (7.55000,1.28000) -- (10.56000,3.40000);
\draw[solGreen, line width=1.42pt]
    (6.26000,1.28000) -- (6.57533,1.28000) -- (10.56000,3.38486);

\draw[solCharcoal!82, line width=0.95pt, dash pattern=on 2.2pt off 1.35pt, line join=miter]
    (6.26000,1.28000) -- (6.61693,1.28000) --
    (6.61693,1.58286) -- (7.98000,1.58286) --
    (7.98000,1.88571) -- (8.61379,1.88571) --
    (8.61379,2.18857) -- (9.03126,2.18857) --
    (9.03126,2.49143) -- (9.47379,2.49143) --
    (9.47379,2.79429) -- (9.89126,2.79429) --
    (9.89126,3.09714) -- (10.33379,3.09714) --
    (10.33379,3.40000) -- (10.56000,3.40000);

\path[fill=white, fill opacity=0.94, draw=black!24, line width=0.40pt, rounded corners=1.4pt]
    (6.34, 2.80) rectangle (8.88, 3.47);
\draw[solCharcoal!82, line width=0.95pt, dash pattern=on 2.2pt off 1.35pt] (6.41, 3.34) -- (6.67, 3.34);
\node[anchor=west, inner xsep=0pt, text height=1.35ex, text depth=0.35ex, font=\fontsize{5.4}{6.0}\selectfont, text=black!84]
    at (6.74, 3.34) {FP4 code of $6\cdot 2^x$};
\draw[solRed, line width=1.18pt] (6.41, 3.135) -- (6.67, 3.135);
\node[anchor=west, inner xsep=0pt, text height=1.35ex, text depth=0.35ex, font=\fontsize{5.4}{6.0}\selectfont, text=solRed]
    at (6.74, 3.135) {Sol-Exp: $7.00+2.0x$};
\draw[solGreen, line width=1.40pt] (6.41, 2.93) -- (6.67, 2.93);
\node[anchor=west, inner xsep=0pt, text height=1.35ex, text depth=0.35ex, font=\fontsize{5.4}{6.0}\selectfont, text=solDarkGreen]
    at (6.74, 2.93) {Sol-Exp: $6.95+1.5x$};

\draw[black!78, line width=0.52pt] (6.26, 1.14) rectangle (10.56, 3.54);

\node[anchor=center, font=\fontsize{7.0}{7.7}\selectfont, text=black!82]
    at (8.41, 0.58) {Intra-group score $x = z_n - m_g$};
\node[anchor=center, font=\fontsize{7.4}{8.1}\selectfont, text=black!90]
    at (8.41, -0.02) {\textbf{(b)} Intra-group code mapping};

\foreach \gb in {13.050, 13.760, 14.470, 15.180, 15.890} {
    \draw[black!18, dotted, line width=0.45pt] (\gb, 1.140) -- (\gb, 3.540);
}

\foreach \yt/\lbl in {1.280/{$2^{-12}$}, 1.987/{$2^{-8}$}, 2.693/{$2^{-4}$}, 3.400/{$2^{0}$}} {
    \draw[black!72, line width=0.48pt] (12.27, \yt) -- (12.34, \yt);
    \node[anchor=east, font=\fontsize{6.5}{7.2}\selectfont, text=black!76]
        at (12.21, \yt) {\lbl};
}
\node[anchor=center, rotate=90, font=\bfseries\fontsize{7.0}{7.7}\selectfont, text=black!86]
    at (11.30, 2.34) {Weight $\hat P$};

\foreach \xt/\lbl in {12.340/{$-12$}, 13.405/{$-9$}, 14.470/{$-6$}, 15.535/{$-3$}, 16.600/{$0$}} {
    \draw[black!72, line width=0.48pt] (\xt, 1.07) -- (\xt, 1.14);
    \node[anchor=north, font=\fontsize{6.8}{7.5}\selectfont, text=black!78]
        at (\xt, 1.04) {\lbl};
}

\draw[solCharcoal, line width=0.90pt, dash pattern=on 2.6pt off 1.7pt]
    (12.340,1.280) -- (16.600,3.400);

\draw[solRed, line width=1.16pt, line join=miter]
    (12.340,1.192) -- (14.972,1.192) -- (14.972,2.767) -- (15.535,2.767) -- (15.535,2.942)
    -- (15.797,2.942) -- (15.797,3.046) -- (15.969,3.046) -- (15.969,3.119) -- (16.152,3.119)
    -- (16.152,3.223) -- (16.324,3.223) -- (16.324,3.297) -- (16.507,3.297) -- (16.507,3.400)
    -- (16.600,3.400);

\draw[solGreen, line width=1.46pt, line join=miter]
    (12.340,1.354) -- (12.470,1.354) -- (12.470,1.457) -- (12.707,1.457) -- (12.707,1.529)
    -- (12.944,1.529) -- (12.944,1.634) -- (13.050,1.634) -- (13.050,1.707) -- (13.180,1.707)
    -- (13.180,1.810) -- (13.417,1.810) -- (13.417,1.882) -- (13.653,1.882) -- (13.653,1.986)
    -- (13.760,1.986) -- (13.760,2.059) -- (13.890,2.059) -- (13.890,2.163) -- (14.127,2.163)
    -- (14.127,2.237) -- (14.364,2.237) -- (14.364,2.340) -- (14.470,2.340) -- (14.470,2.414)
    -- (14.600,2.414) -- (14.600,2.517) -- (14.837,2.517) -- (14.837,2.589) -- (15.073,2.589)
    -- (15.073,2.694) -- (15.180,2.694) -- (15.180,2.767) -- (15.310,2.767) -- (15.310,2.870)
    -- (15.547,2.870) -- (15.547,2.942) -- (15.784,2.942) -- (15.784,3.046) -- (15.890,3.046)
    -- (15.890,3.119) -- (16.020,3.119) -- (16.020,3.223) -- (16.257,3.223) -- (16.257,3.295)
    -- (16.493,3.295) -- (16.493,3.400) -- (16.600,3.400);

\path[fill=white, fill opacity=0.94, draw=black!24, line width=0.38pt, rounded corners=1.2pt]
    (15.10, 1.21) rectangle (16.53, 1.84);
\draw[solCharcoal!82, line width=0.85pt, dash pattern=on 2.4pt off 1.5pt] (15.17, 1.73) -- (15.41, 1.73);
\node[anchor=west, inner xsep=0pt, text height=1.35ex, text depth=0.35ex, font=\fontsize{5.2}{5.8}\selectfont, text=black!84]
    at (15.47, 1.73) {Exact};
\draw[solRed, line width=1.08pt] (15.17, 1.525) -- (15.41, 1.525);
\node[anchor=west, inner xsep=0pt, text height=1.35ex, text depth=0.35ex, font=\fontsize{5.2}{5.8}\selectfont, text=solRed]
    at (15.47, 1.525) {Static E2M1};
\draw[solGreen, line width=1.35pt] (15.17, 1.32) -- (15.41, 1.32);
\node[anchor=west, inner xsep=0pt, text height=1.35ex, text depth=0.35ex, font=\fontsize{5.2}{5.8}\selectfont, text=solDarkGreen]
    at (15.47, 1.32) {Sol-Exp};

\draw[black!78, line width=0.52pt] (12.34, 1.14) rectangle (16.60, 3.54);

\node[anchor=center, font=\fontsize{7.0}{7.7}\selectfont, text=black!82]
    at (14.47, 0.58) {Row-shifted score $z_n - m_{\text{row}}$};
\node[anchor=center, font=\fontsize{7.4}{8.1}\selectfont, text=black!90]
    at (14.47, -0.02) {\textbf{(c)} Inter-group scaling (6 groups)};

\end{tikzpicture}
\endgroup}\par
    \caption{\revtwo{\textbf{Sol-Exp direct NVFP4 mapping.} (a)~Normal E2M1 doubles every two codes, mapping $3,5,7$ to $1.5,3,6$; hatched code~$1$ is subnormal. (b)~Eq.~\eqref{eq:code_predict}: slope~$1.5$ keeps code~$1$ above the dotted $0.5$ cutoff where slope~$2$ clips early. (c)~Six dotted groups at $m_g{-}m_{\text{row}}\in\{0,-2,\dots,-10\}$: UE4M3 scales track to $2^{-12}$; static E2M1 clips $<-4.6$.}}
    \label{fig:fp8_kernel}
\end{figure}
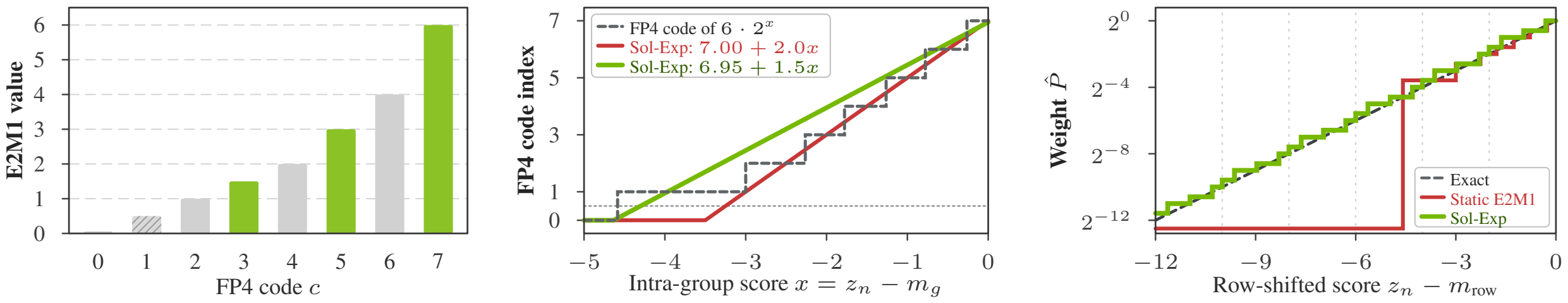

\vspace{-2pt}
\paragraph{Intra-Group FP4 Code Mapping.}
For the second factor in Eq.~\eqref{eq:nvfp4_factor}, each entry needs a $4$-bit E2M1 code $c_n\in\{0,\ldots,7\}$, decoding to $\{0,0.5,1,1.5,2,3,4,6\}$, to represent $6\cdot 2^{z_n-m_g}\in(0,6]$. In Figure~\ref{fig:fp8_kernel}(a), normal E2M1 values halve every two codes along the odd $7,5,3\mapsto 6,3,1.5$ and even $6,4,2\mapsto 4,2,1$ ladders, matching how $6\cdot 2^{z_n-m_g}$ halves per unit drop. Because E2M1's decoded values are already exponentially spaced, evaluating $\exp_2(\cdot)$ via SFUs only to quantize onto them is redundant; we instead map logits directly to codes via an affine rule:
\begin{equation}
    u_n=c_0+\alpha\,(z_n-m_g),\qquad
    c_n=\operatorname{Round}\!\big(\operatorname{clip}_{[0,7]}(u_n)\big).
    \label{eq:code_predict}
\end{equation}
Halving every two codes suggests the baseline $u_n=7+2(z_n-m_g)$, yet moving from code~$3$ to subnormal code~$1$ drops the value threefold from $1.5$ to $0.5$, causing slope~$2$ to round tail weights to zero early. We instead adopt $(\alpha,c_0)=(1.5,6.95)$ to preserve tail weights in Figure~\ref{fig:fp8_kernel}(b) and ablate this choice in Sec.~\ref{sec:exp_ablation}.

\vspace{-2pt}
\paragraph{Inter-Group FP8 Scale Mapping.}
Eq.~\eqref{eq:code_predict} maps every group peak to code~$7$, or value~$6$, erasing relative magnitudes across groups; we restore them via a shared FP8 scale for the first factor of Eq.~\eqref{eq:nvfp4_factor}. By row-scale invariance in Eq.~\eqref{eq:operator}, dropping $6^{-1}$ and subtracting a row offset $b$ centers the row in normal UE4M3, targeting $\gamma_g\approx 2^{m_g-b}$. Mirroring E2M1, normal UE4M3 has a $3$-bit mantissa and doubles every eight codes from byte~$56$ at $2^{7-7}=1$, yielding both the scale byte and its rounding residual linearly without SFUs:
\begin{equation}
    \bar m_g=\frac{\lfloor 8(m_g-b)\rfloor}{8},\qquad
    \gamma_g\;\mapsto\;\text{byte}\;56+8\bar m_g,\qquad
    \delta_g=(m_g-b)-\bar m_g\in\big[0,\tfrac{1}{8}\big).
    \label{eq:scale_map}
\end{equation}
Folding $\delta_g$ back into Eq.~\eqref{eq:code_predict} replaces $z_n-m_g$ with $z_n-b-\bar m_g$, tracking exact weights down to $2^{-12}$ in Figure~\ref{fig:fp8_kernel}(c).

\vspace{-2pt}
\paragraph{Folding the Per-Block Smoothing Offset.}
Reconstructing full logits $s_n=\Delta S_n+\tilde S_{ij}$ from Eq.~\eqref{eq:aas} would naively cost an extra addition per key before softmax. Because Sol-Exp is affine in $z_n$, however, $\tilde S_{ij}$ never needs to be added per entry: we add it once to $m_g=(\max_{t\in g}\Delta S_t+\tilde S_{ij})\log_2 e$ and fold it into the group intercept:
\begin{equation}
    u_n=(\alpha\log_2 e)\,\hlR{\Delta S_n}+\beta_{ij,g},\qquad
    \beta_{ij,g}=c_0+\alpha\big(\hlC{\tilde S_{ij}}\log_2 e-b-\bar m_g\big).
    \label{eq:expcast}
\end{equation}
Each residual $\Delta S_n$ thus maps to $u_n$ in one fused multiply-add (FMA), absorbing key smoothing at zero per-key cost.

\clearpage
\setlength{\abovedisplayskip}{7pt plus 2pt minus 1pt}
\setlength{\belowdisplayskip}{7pt plus 2pt minus 1pt}
\setlength{\abovedisplayshortskip}{7pt plus 2pt minus 1pt}
\setlength{\belowdisplayshortskip}{7pt plus 2pt minus 1pt}

\paragraph{Direct Bit-Packing via FP8 Subnormals.}
Finally, Eq.~\eqref{eq:expcast} outputs a continuous \emph{code index} $u_n$ rather than a weight value, so direct FP4 casting fails: at $z_n-m_g=-4$, Eq.~\eqref{eq:code_predict} yields $u_n=0.95$, which casts to $1.0$ instead of code~$1$ at $0.5$. To avoid scalar float-to-integer rounding and FP16 staging, we exploit E4M3 FP8 subnormals spaced by $2^{-9}=1/512$:
\begin{equation}
    \operatorname{E4M3}\!\left(\frac{\operatorname{clip}_{[0,7]}(u_n)}{512}\right)
    = \texttt{0000}\Vert\mathrm{bits}_4(c_n),
    \qquad c_n \in \{0,\ldots,7\}.
    \label{eq:bitpack}
\end{equation}
Folding $1/512$ into Eq.~\eqref{eq:expcast} and casting to FP8 with negative clamping rounds $u_n/512$ into the low nibble, leaving the high nibble zero; one integer multiply-add then shifts odd bytes left by four bits into the empty high nibbles of even bytes, emitting a 32-bit NVFP4 $P$ word directly for \texttt{tcgen05} $P{\cdot}V$ MMA in nine instructions per eight scores.
\vspace{0pt}
\end{revtwoblock}

\section{Experiments}
\label{sec:exps}

\subsection{Experimental Setup}
\label{sec:setup}

\paragraph{Models.}
We evaluate \ourmethod{} on the state-of-the-art open-source video generation model MiniMax~H3~\cite{minimaxh3} and its few-step distilled variants (HyperFlow~\cite{hyperflow2026} and Pika-H3-Flex~\cite{pikah3flex2026}) across text-to-video-audio (T2VA), first-last-frame-to-video-audio (FL2VA), and reference-to-video-audio (Ref2VA) at 10\,s, $1344{\times}768$ resolution. We also evaluate native 4K multi-reference image editing on MiniMax-H3-Image~\cite{minimaxh3image2026} and 2K video refinement on Open-H3-Regenerate-2K~\cite{openh3regen2k2026}.

\vspace{-3pt}
\paragraph{Metrics.}
Under the training-free setting, we measure fidelity to dense attention using PSNR, SSIM, and LPIPS, and evaluate video generation quality with VBench~\cite{huang2024vbench}. For training-based comparisons, we follow~\cite{xi2026vdn} to evaluate no-reference video quality and motion. For efficiency, we report wall-clock latency and speedup at both the attention-kernel and end-to-end denoising levels across three Blackwell GPUs: NVIDIA B300, RTX~PRO~6000, and RTX~5090.

\vspace{-3pt}
\paragraph{Baselines.}
We use FlashAttention-4~(FA4)~\cite{zadouri2026flashattention} as our dense baseline and compare end-to-end against training-free quantized and sparse methods, including SageAttention3~\cite{zhang2025sageattention3}, SVG2~\cite{yang2025sparse}, SVG-EAR~\cite{zhou2026svgear}, and Sol-Attn~\cite{li2026solattn}, as well as trained FastH3~\cite{fastvideo2026fasth3v2} and VDN~\cite{xi2026vdn}. On Blackwell, SVG2 and SVG-EAR run on optimized block sparse backends such as KPage~\cite{feng2026kpage}. For kernel efficiency, we further compare cuDNN BSA, Attn-QAT~\cite{zhang2026attnqat}, and VC-Attention~\cite{li2026vcattention,openvc2026}.

\vspace{-3pt}
\paragraph{Implementation.}\label{sec:kernel}\label{sec:order}
We implement CUDA kernels for Blackwell SM103 and SM120 with block sizes $B_q{=}128$ and $B_k{=}64$. We apply Hadamard rotation to $Q$ and $K$, initialize video tokens in $4{\times}4{\times}4$ spatio-temporal cubes, and reorder tokens per denoising step via balanced reassignment to their nearest key-block centroid $\bar{\boldsymbol{K}}_j$ in Hadamard space. Except for attention, all experiments share the same optimized pipeline with fused operators, e.g., RMSNorm and RoPE.

\subsection{Kernel Efficiency Evaluation}
\label{sec:exp_eff}

\revtwo{Figure~\ref{fig:efficiency} reports the kernel speedup of \ourmethod{} over FA4 at 64K tokens with shape \mbox{B1-H56-D128}, where B, H, and D denote batch size, number of attention heads, and head dimension.
In Figure~\ref{fig:efficiency}(a), \ourmethod{} achieves $10.9\times$--$18.1\times$ speedups over FA4 at 80\% sparsity across NVIDIA B300, RTX~PRO~6000, and RTX~5090, including routing overhead, outperforming BF16 and FP8 BSA.
In Figure~\ref{fig:efficiency}(b), the speedup of \ourmethod{} scales smoothly from 70\% to 90\% sparsity across all three Blackwell GPUs, reaching $18.4\times$ on B300, $21.3\times$ on RTX~PRO~6000, and $33.7\times$ on RTX~5090.}

\vspace{-2pt}
\revtwo{Figure~\ref{fig:efficiency}(c) evaluates the 0\% sparsity setting, where \ourmethod{} achieves $2.6\times$, $3.3\times$, and $4.7\times$ speedups over FA4 on B300, RTX~PRO~6000, and RTX~5090, respectively.
Even without sparsification, \ourmethod{} achieves the highest speedup among evaluated dense baselines on each GPU, showing that its gains extend beyond skipping attention blocks.}

\vspace{4pt}
\noindent\begin{minipage}{\linewidth}
    \centering
    \captionsetup{aboveskip=5pt,belowskip=0pt}
    \input{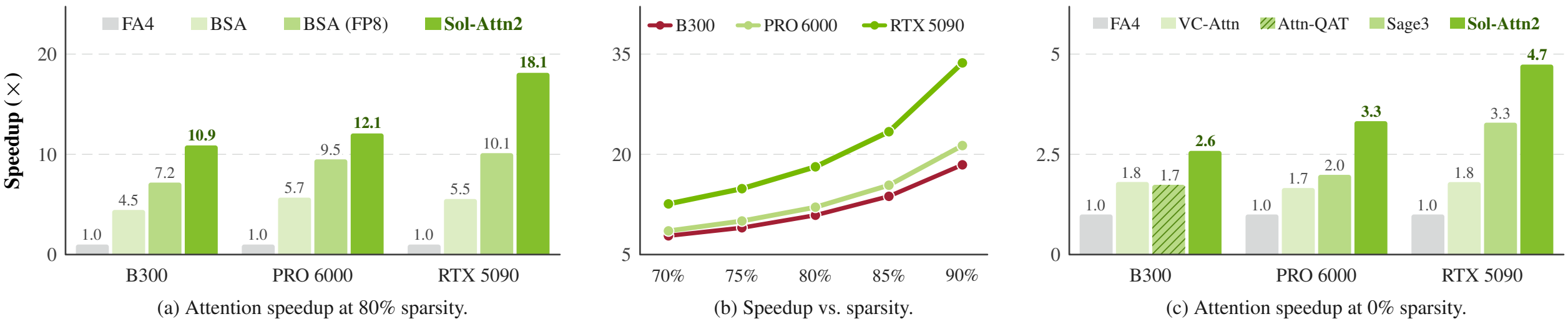}
    \captionof{figure}{\revtwo{\textbf{Kernel efficiency across Blackwell GPUs.} Results are measured at 64K tokens with shape \mbox{B1-H56-D128}.}}
    \label{fig:efficiency}
\end{minipage}

\clearpage
\begin{table*}[!t]
\colorlet{nvgreen}{nvgreen!78}
\vspace{-4pt}
\centering
\scriptsize
\renewcommand{\arraystretch}{0.88}
\setlength{\tabcolsep}{1.8pt}
\caption{Quality and efficiency comparison of low-bit dense and sparse attention for 10\,s video-audio generation across T2VA, FL2VA, and Ref2VA on B300. $\dagger$:~re-implementation of SM103 SageAttention3~\cite{zhang2025sageattention3} based on FlashInfer~\cite{ye2025flashinfer}.}
\label{tab:video_results}
\begin{tabular*}{\linewidth}{@{\hspace{3pt}\extracolsep{\fill}}lccccccc ccc cccc}
\toprule
\multirow{2}{*}{\textbf{Method}}
& \multicolumn{7}{c}{\textbf{VBench}$\uparrow$}
& \multicolumn{3}{c}{\textbf{Similarity}}
& \multicolumn{4}{c}{\textbf{Efficiency}} \\
\cmidrule(r{0.25em}){2-8} \cmidrule(l{0.25em}r{0.25em}){9-11} \cmidrule(l{0.25em}){12-15}
& \makebox[2.60em][c]{\textbf{SC}} & \makebox[2.60em][c]{\textbf{BC}} & \makebox[2.60em][c]{\textbf{MS}} & \makebox[2.60em][c]{\textbf{TF}} & \makebox[2.60em][c]{\textbf{AQ}} & \makebox[2.60em][c]{\textbf{IQ}} & \makebox[2.60em][c]{\textbf{Avg.}}
& \textbf{PSNR}$\uparrow$ & \textbf{SSIM}$\uparrow$ & \textbf{LPIPS}$\downarrow$
& \textbf{Precision} & \textbf{Sparsity} & \textbf{Latency}$\downarrow$ & \textbf{Speedup}$\uparrow$ \\
\midrule
\multicolumn{15}{c}{\makebox[29.6em][l]{\textit{\makebox[5.7em][l]{\textbf{MiniMax H3}}\,$\mid$\,\makebox[3.0em][r]{T2VA}\,$\mid$\,50 steps, 1344$\times$768, 10\,s, 74K tokens}}} \\
\midrule
FA4 & 86.65 & 93.56 & 98.79 & 97.19 & 62.95 & 69.01 & 84.69 & -- & -- & -- & \makebox[2.1em][r]{BF16} & \phantom{0}0.0\% & 380.6\,s & 1.00$\times$ \\
Sage3$^\dagger$ & 86.72 & 93.88 & 98.84 & 97.47 & 62.09 & 66.75 & 84.29 & 24.46 & 0.818 & 0.152 & \makebox[2.1em][r]{FP4} & \phantom{0}0.0\% & 342.8\,s & 1.11$\times$ \\
\hlrow
\ourmethod{} & 86.66 & 93.28 & 98.78 & 97.22 & 62.77 & 68.39 & 84.52 & 24.94 & 0.826 & 0.130 & \makebox[2.1em][r]{FP4} & \phantom{0}0.0\% & 279.1\,s & 1.36$\times$ \\
\cmidrule(lr){1-15}
SVG2 & 86.01 & 94.21 & 98.87 & 97.70 & 61.94 & 65.17 & 83.98 & 22.39 & 0.756 & 0.221 & \makebox[2.1em][r]{BF16} & 79.2\% & 314.8\,s & 1.21$\times$ \\
SVG-EAR & 86.59 & 94.16 & 98.87 & 97.52 & 62.72 & 66.94 & 84.47 & 25.46 & 0.835 & 0.135 & \makebox[2.1em][r]{BF16} & 80.2\% & 325.8\,s & 1.17$\times$ \\
Sol-Attn & 86.26 & 93.80 & 98.69 & 97.00 & 62.82 & 69.71 & 84.71 & 20.53 & 0.714 & 0.244 & \makebox[2.1em][r]{BF16} & 80.3\% & 282.9\,s & 1.35$\times$ \\
\hlrow
\ourmethod{} & 86.37 & 93.26 & 98.72 & 97.17 & 62.61 & 68.45 & 84.43 & 23.66 & 0.797 & 0.156 & \makebox[2.1em][r]{FP4} & 80.0\% & 219.8\,s & 1.73$\times$ \\
\midrule
\multicolumn{15}{c}{\makebox[29.6em][l]{\textit{\makebox[5.7em][l]{\textbf{HyperFlow}}\,$\mid$\,\makebox[3.0em][r]{FL2VA}\,$\mid$\,\phantom{0}8 steps, 1344$\times$768, 10\,s, 75K tokens}}} \\
\midrule
FA4 & 88.82 & 94.59 & 99.06 & 97.97 & 62.34 & 70.24 & 85.50 & -- & -- & -- & \makebox[2.1em][r]{BF16} & \phantom{0}0.0\% & \phantom{0}64.3\,s & 1.00$\times$ \\
Sage3$^\dagger$ & 88.96 & 94.55 & 99.11 & 98.13 & 62.44 & 69.00 & 85.36 & 25.93 & 0.850 & 0.118 & \makebox[2.1em][r]{FP4} & \phantom{0}0.0\% & \phantom{0}57.4\,s & 1.12$\times$ \\
\hlrow
\ourmethod{} & 88.88 & 94.86 & 99.06 & 97.98 & 62.33 & 70.08 & 85.53 & 25.81 & 0.845 & 0.110 & \makebox[2.1em][r]{FP4} & \phantom{0}0.0\% & \phantom{0}47.4\,s & 1.36$\times$ \\
\cmidrule(lr){1-15}
SVG2 & 89.06 & 94.68 & 99.14 & 98.27 & 62.27 & 67.38 & 85.13 & 23.03 & 0.779 & 0.189 & \makebox[2.1em][r]{BF16} & 81.7\% & \phantom{0}63.3\,s & 1.02$\times$ \\
SVG-EAR & 89.00 & 94.81 & 99.14 & 98.18 & 62.43 & 68.86 & 85.40 & 26.85 & 0.862 & 0.105 & \makebox[2.1em][r]{BF16} & 81.0\% & \phantom{0}66.3\,s & 0.97$\times$ \\
Sol-Attn & 88.69 & 94.71 & 99.00 & 97.83 & 62.28 & 70.18 & 85.45 & 22.60 & 0.791 & 0.169 & \makebox[2.1em][r]{BF16} & 80.0\% & \phantom{0}49.3\,s & 1.30$\times$ \\
\hlrow
\ourmethod{} & 88.83 & 94.77 & 99.03 & 97.95 & 62.51 & 69.92 & 85.50 & 24.40 & 0.823 & 0.133 & \makebox[2.1em][r]{FP4} & 80.2\% & \phantom{0}39.7\,s & 1.62$\times$ \\
\midrule
\multicolumn{15}{c}{\makebox[30.2em][l]{\textit{\makebox[5.7em][l]{\textbf{Pika-H3-Flex}}\,$\mid$\,\makebox[3.0em][r]{Ref2VA}\,$\mid$\,\phantom{0}6 steps, 1344$\times$768, 10\,s, 103K tokens}}} \\
\midrule
FA4 & 90.26 & 93.98 & 99.07 & 98.15 & 68.73 & 73.04 & 87.20 & -- & -- & -- & \makebox[2.1em][r]{BF16} & \phantom{0}0.0\% & \phantom{0}83.2\,s & 1.00$\times$ \\
Sage3$^\dagger$ & 90.21 & 94.27 & 99.16 & 98.38 & 68.79 & 72.07 & 87.15 & 23.43 & 0.780 & 0.144 & \makebox[2.1em][r]{FP4} & \phantom{0}0.0\% & \phantom{0}72.1\,s & 1.15$\times$ \\
\hlrow
\ourmethod{} & 90.41 & 93.80 & 99.14 & 98.23 & 68.71 & 72.52 & 87.13 & 23.16 & 0.771 & 0.133 & \makebox[2.1em][r]{FP4} & \phantom{0}0.0\% & \phantom{0}56.9\,s & 1.46$\times$ \\
\cmidrule(lr){1-15}
SVG2 & 90.62 & 94.23 & 99.15 & 98.40 & 68.73 & 71.68 & 87.14 & 23.02 & 0.753 & 0.163 & \makebox[2.1em][r]{BF16} & 81.2\% & \phantom{0}75.3\,s & 1.11$\times$ \\
SVG-EAR & 90.52 & 94.16 & 99.14 & 98.39 & 68.81 & 72.18 & 87.20 & 23.81 & 0.782 & 0.141 & \makebox[2.1em][r]{BF16} & 81.3\% & \phantom{0}77.5\,s & 1.08$\times$ \\
Sol-Attn & 90.10 & 93.87 & 99.13 & 98.08 & 68.36 & 72.81 & 87.06 & 20.39 & 0.692 & 0.212 & \makebox[2.1em][r]{BF16} & 80.6\% & \phantom{0}57.5\,s & 1.45$\times$ \\
\hlrow
\ourmethod{} & 90.47 & 94.26 & 99.12 & 98.20 & 68.26 & 72.42 & 87.12 & 21.94 & 0.721 & 0.167 & \makebox[2.1em][r]{FP4} & 80.2\% & \phantom{0}40.5\,s & 2.05$\times$ \\
\bottomrule
\end{tabular*}
\end{table*}

\subsection{Visual Generation Evaluation}
\label{sec:exp_time}
\label{sec:exp_density}
\label{sec:exp_stack}

\begin{figure*}[!t]
    \centering
    \captionsetup{aboveskip=4pt,belowskip=0pt}
    \input{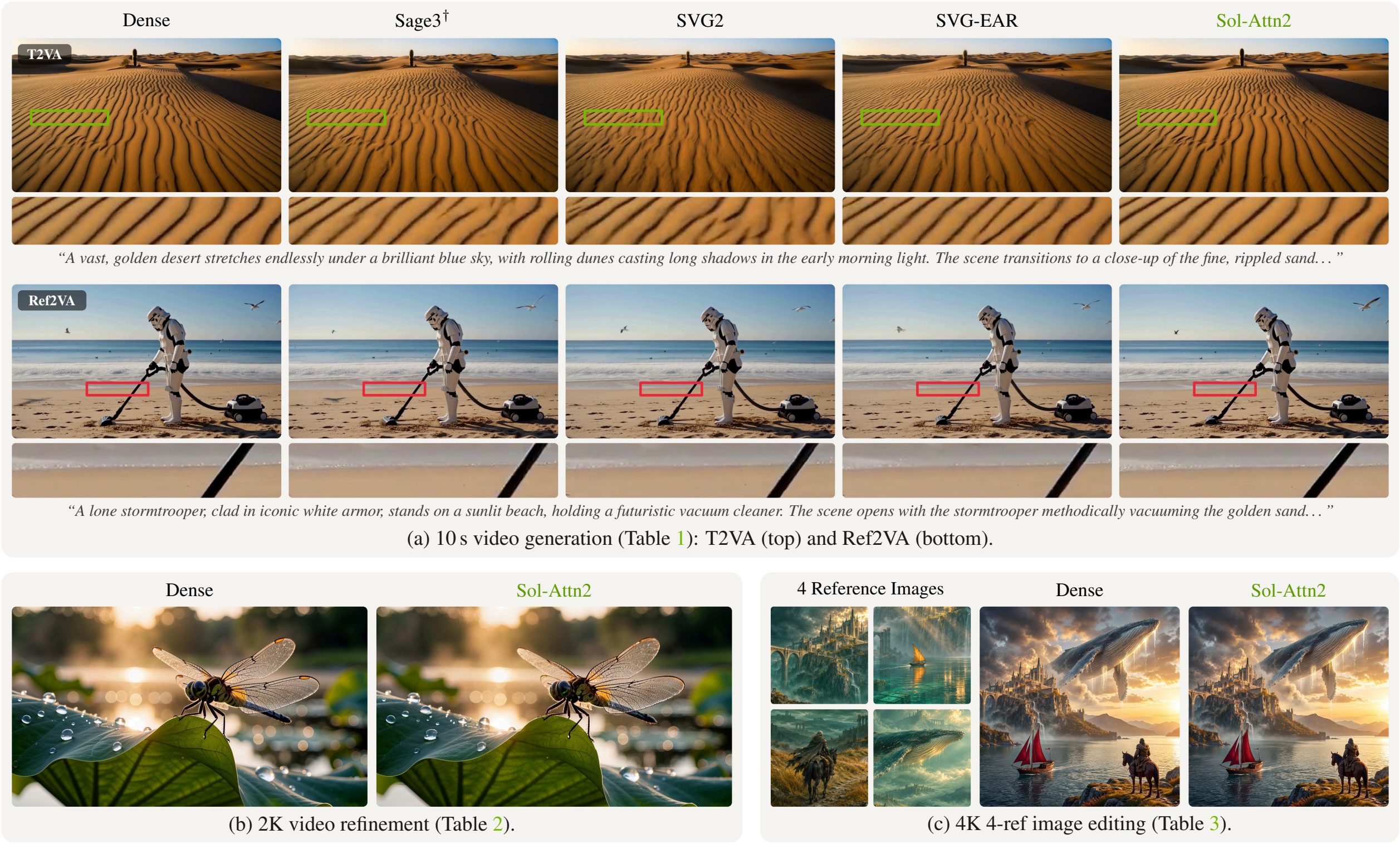}
    \caption{\revtwo{\textbf{Qualitative comparison on B300.} Settings match Tables~\ref{tab:video_results}--\ref{tab:h3img}. \textbf{(a)}~On 10\,s T2VA and Ref2VA, \ourmethod{} preserves fine sand ripples and vacuum geometry where dense 4-bit Sage3$^\dagger$ and sparse baselines blur or distort. \textbf{(b)}~On 2K video refinement and \textbf{(c)}~4K multi-reference image editing, \ourmethod{} closely matches dense quality.}}
    \label{fig:qual_t1}
\end{figure*}

\paragraph{Video-Audio Generation.}
\revtwo{Table~\ref{tab:video_results} evaluates \ourmethod{} against dense 4-bit Sage3$^\dagger$ and ${\sim}80\%$ BF16 sparse baselines across T2VA, FL2VA, and Ref2VA on B300.
At $0\%$ sparsity, \ourmethod{} achieves $1.36$--$1.46\times$ speedup over FA4, outperforming Sage3$^\dagger$ in speed, LPIPS, and VBench image quality, and outpacing all BF16 sparse baselines.
At $80\%$ sparsity, it reaches $1.62$--$2.05\times$ speedup with minimal quality drop relative to dense 4-bit \ourmethod{} while closely preserving FA4 VBench scores, as shown in Figure~\ref{fig:qual_t1}.
In contrast, SVG2 and SVG-EAR incur heavy $k$-means overhead, reaching only $1.02\times$ and $0.97\times$ speedup on HyperFlow, whereas Sol-Attn degrades similarity to FA4.}

\vspace{2pt}
\paragraph{End-to-End Latency Breakdown and Warmup Floor.}
\revtwo{Figure~\ref{fig:exp_fullstack} decomposes B300 DiT latency into non-attention layers, BF16 dense warmup, and 4-bit \ourmethod{} attention.
At $80\%$ sparsity in Figures~\ref{fig:exp_fullstack}(a)--(b), active attention shrinks to $22\%$ of runtime while non-attention layers and warmup form the other $78\%$; keeping the first 2 steps dense on 8-step HyperFlow incurs a higher warmup share than the first 10 on 50-step MiniMax~H3, limiting speedup to $1.62\times$ versus $1.73\times$.
Further gains thus require accelerating non-attention layers: at $90\%$ sparsity in Figure~\ref{fig:exp_fullstack}(c), Sol-Engine cuts non-attention time from $17.6$\,s to $9.4$\,s for $2.35\times$, and W4A4 QAD reaches $4.69\times$ in Figure~\ref{fig:title}(f).}

\vspace{11pt}
\noindent\begin{minipage}{\linewidth}
    \centering
    \captionsetup{aboveskip=8pt,belowskip=0pt}
    \input{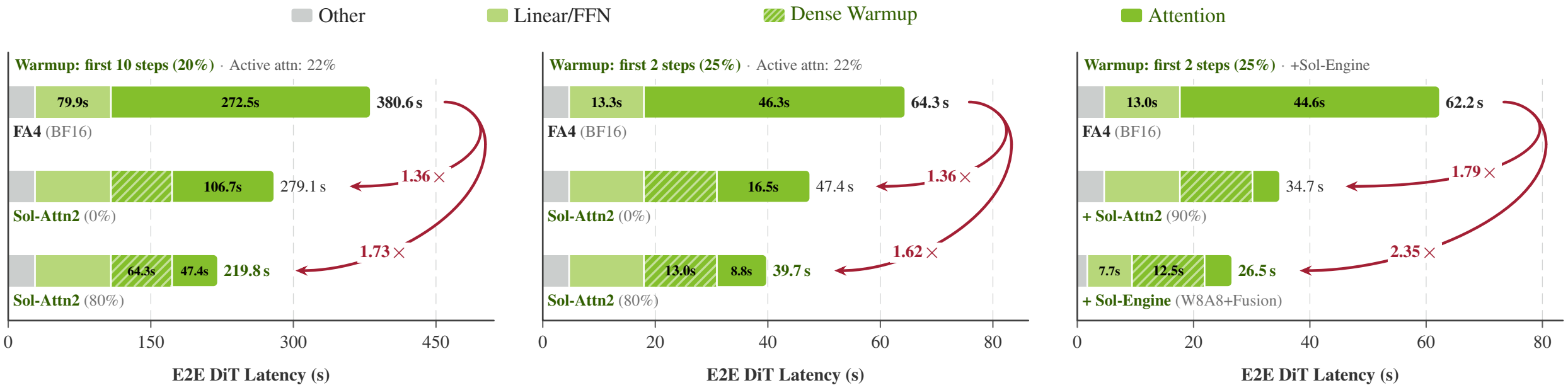}
    \captionof{figure}{\revtwo{\textbf{End-to-end DiT latency breakdown on NVIDIA B300.} Totals are measured; module splits are estimated from per-step profiling. Warmup covers the first 10 or 2 steps plus two dense layers; \textbf{(c)}~adds Sol-Engine.}}
    \label{fig:exp_fullstack}
\end{minipage}

\clearpage
\begin{table*}[!t]
    \centering
    \begin{minipage}[t]{0.492\linewidth}
        \centering
        \captionof{table}{\revtwo{2K video refinement on Open-H3-Regenerate-2K~\cite{openh3regen2k2026} on B300 at 3 steps and 133.2K tokens.}}
        \label{tab:regen2k}
        \begingroup
\colorlet{nvgreen}{nvgreen!78}
\centering
\fontsize{6.0}{7.2}\selectfont
\setlength{\tabcolsep}{1.0pt}
\renewcommand{\arraystretch}{1.08}
\begin{tabular*}{\linewidth}{@{\hspace{1.5pt}\extracolsep{\fill}}l ccc ccc ccc@{\hspace{1.5pt}}}
\toprule
\multirow{2}{*}{\textbf{Method}}
& \multicolumn{3}{c}{\textbf{UniPercept}$\uparrow$}
& \multicolumn{3}{c}{\textbf{Similarity}}
& \multicolumn{3}{c}{\textbf{Efficiency}} \\
\cmidrule(r{0.2em}){2-4} \cmidrule(l{0.2em}r{0.2em}){5-7} \cmidrule(l{0.2em}){8-10}
& \textbf{IAA} & \textbf{IQA} & \textbf{ISTA}
& \textbf{PSNR}$\uparrow$ & \textbf{SSIM}$\uparrow$ & \textbf{LPIPS}$\downarrow$
& \textbf{Sp.} & \textbf{Lat.}$\downarrow$ & \textbf{Spd.}$\uparrow$ \\
\midrule
FA4 & 68.41 & 75.23 & 45.63 & -- & -- & -- & \phantom{0}0.0\% & 71.3s & 1.00$\times$ \\
BSA & 67.68 & 74.22 & 45.62 & 26.88 & 0.859 & 0.123 & 89.8\% & 29.0s & 2.46$\times$ \\
Sol-Attn & 68.45 & 74.86 & 45.52 & 27.27 & 0.865 & 0.107 & 89.8\% & 33.7s & 2.11$\times$ \\
\hlrow
\ourmethod{} & 68.75 & 74.68 & 45.47 & 26.38 & 0.845 & 0.125 & 90.2\% & 21.4s & 3.32$\times$ \\
\bottomrule
\end{tabular*}
\endgroup

    \end{minipage}\hfill
    \begin{minipage}[t]{0.492\linewidth}
        \centering
        \captionof{table}{\revtwo{4K image editing on MiniMax-H3-Image~\cite{minimaxh3image2026} on B300 at 6 steps, 4 references, and 37.0K tokens.}}
        \label{tab:h3img}
        \begingroup
\colorlet{nvgreen}{nvgreen!78}
\centering
\fontsize{6.0}{7.2}\selectfont
\setlength{\tabcolsep}{1.0pt}
\renewcommand{\arraystretch}{1.08}
\begin{tabular*}{\linewidth}{@{\hspace{1.5pt}\extracolsep{\fill}}l ccc ccc ccc@{\hspace{1.5pt}}}
\toprule
\multirow{2}{*}{\textbf{Method}}
& \multicolumn{3}{c}{\textbf{Edit Quality}$\uparrow$}
& \multicolumn{3}{c}{\textbf{Similarity}}
& \multicolumn{3}{c}{\textbf{Efficiency}} \\
\cmidrule(r{0.2em}){2-4} \cmidrule(l{0.2em}r{0.2em}){5-7} \cmidrule(l{0.2em}){8-10}
& \textbf{CLIP-T} & \textbf{CLIP-I} & \textbf{DINO}
& \textbf{PSNR}$\uparrow$ & \textbf{SSIM}$\uparrow$ & \textbf{LPIPS}$\downarrow$
& \textbf{Sp.} & \textbf{Lat.}$\downarrow$ & \textbf{Spd.}$\uparrow$ \\
\midrule
FA4 & 29.24 & 74.22 & 40.42 & -- & -- & -- & \phantom{0}0.0\% & 15.3s & 1.00$\times$ \\
BSA & 29.46 & 73.77 & 40.36 & 25.37 & 0.904 & 0.090 & 79.2\% & 12.4s & 1.23$\times$ \\
Sol-Attn & 29.53 & 73.93 & 40.35 & 25.55 & 0.909 & 0.084 & 79.2\% & 13.3s & 1.15$\times$ \\
\hlrow
\ourmethod{} & 29.15 & 74.57 & 40.28 & 28.07 & 0.939 & 0.056 & 79.2\% & 11.1s & 1.38$\times$ \\
\bottomrule
\end{tabular*}
\endgroup

    \end{minipage}
\end{table*}
\begin{table*}[t]
\colorlet{nvgreen}{nvgreen!78}
\centering
\scriptsize
\setlength{\tabcolsep}{2.5pt}
\caption{Comparison with 8-step training-based acceleration methods on video quality.}
\label{tab:trained}
\begin{tabular*}{\linewidth}{@{\hspace{3pt}\extracolsep{\fill}}l cccc ccc cc c cccc}
\toprule
\multirow{2}{*}{\textbf{Method}} & \multicolumn{4}{c}{\textbf{Video quality}$\uparrow$} & \multicolumn{3}{c}{\textbf{FIRM-Video}$\uparrow$} & \multicolumn{2}{c}{\textbf{FL2VA}$\uparrow$} & \textbf{Motion} & \multicolumn{4}{c}{\textbf{Efficiency}} \\
\cmidrule(r{0.25em}){2-5} \cmidrule(l{0.25em}r{0.25em}){6-8} \cmidrule(l{0.25em}r{0.25em}){9-10} \cmidrule(l{0.25em}r{0.25em}){11-11} \cmidrule(l{0.25em}){12-15}
& \textbf{VQA$_A$} & \textbf{VQA$_T$} & \textbf{Q-Align} & \textbf{DOVER++} & \textbf{IF} & \textbf{PQ} & \textbf{WC} & \textbf{PSNR} & \textbf{SSIM} & \textbf{RAFT} & \textbf{NFE} & \textbf{Time (s)} & \textbf{Mem. (GB)} & \textbf{Speedup}$\uparrow$ \\
\midrule
Dense (HyperFlow) & 35.34 & 88.20 & 93.60 & 58.32 & 2.27 & 4.47 & 2.07 & 28.44 & 0.853 & 9.77 & 8 & 135.28 & 88.5 & 1.00$\times$ \\
FastH3~\cite{fastvideo2026fasth3v2} & 34.95 & 83.26 & 94.24 & 54.56 & 2.30 & 4.20 & 1.93 & -- & -- & 8.54 & 8 & 104.73 & 65.8 & 1.29$\times$ \\
VDN~\cite{xi2026vdn} & 32.33 & 91.41 & 94.88 & 58.82 & 2.27 & 4.43 & 2.07 & 28.70 & 0.858 & 9.80 & 8 & 46.49 & 70.9 & 2.91$\times$ \\
\hlrow
\ourmethod{} + QAD & 31.99 & 87.16 & 93.40 & 57.44 & 2.20 & 4.40 & 2.07 & 26.56 & 0.794 & 7.72 & 8 & 36.66 & 32.0 & 3.69$\times$ \\
\bottomrule
\end{tabular*}
\end{table*}

\paragraph{2K Video Refinement.}
\revtwo{Table~\ref{tab:regen2k} evaluates 2K video refinement at $2560{\times}1440$ resolution and 133.2K tokens. At $90.2\%$ sparsity, \ourmethod{} cuts DiT latency from $71.3$\,s to $21.4$\,s for a $3.32\times$ speedup, outpacing cuDNN BSA at $2.46\times$ and Sol-Attn at $2.11\times$. Meanwhile, it attains the highest UniPercept~\cite{cao2025unipercept,liu2026solrefiner} IAA of $68.75$, keeps IQA and ISTA within $0.55$ and $0.16$ of FA4, and outperforms BSA on both IAA and IQA, as shown in Figure~\ref{fig:qual_t1}(b).}

\vspace{-5pt}
\paragraph{4K Image Editing.}
\revtwo{Table~\ref{tab:h3img} reports native 4K four-reference image editing at $4096{\times}4096$ resolution and 37.0K tokens under identical lossless non-attention fusion across all methods. At matched $79.2\%$ sparsity, \ourmethod{} cuts DiT latency from $15.3$\,s to $11.1$\,s for $1.38\times$ end-to-end speedup, outperforming BSA at $1.23\times$ and Sol-Attn at $1.15\times$; its $1.69\times$ speedup over the four sparse steps reflects two dense warmup steps. It improves PSNR by $2.52$--$2.70$\,dB over both baselines, reaching $28.07$\,dB PSNR, $0.939$ SSIM, and $0.056$ LPIPS, while attaining the highest CLIP-I of $74.57$ with matched CLIP-T~\cite{radford2021clip} and DINO~\cite{caron2021dino}, as shown in Figures~\ref{fig:title}(c) and~\ref{fig:qual_t1}(c).}

\vspace{-5pt}
\paragraph{Comparison with Training-Based Acceleration.}
Table~\ref{tab:trained} compares \ourmethod{} against 8-step trained FastH3~\cite{fastvideo2026fasth3v2} and VDN~\cite{xi2026vdn} on 14.4\,s video generation on one B300 GPU.
Applying 200-step W4A4 QAD to HyperFlow with \ourmethod{} at $80\%$ sparsity cuts latency from $135.28$\,s to $36.66$\,s ($3.69\times$ vs.\ dense; $1.27\times$ vs.\ VDN, $2.86\times$ vs.\ FastH3) and lowers peak memory by $55\%$ to $32.0$\,GB versus VDN, at the cost of lower FL2VA fidelity and RAFT motion magnitude.

\subsection{Ablation Study}
\label{sec:exp_ablation}
\label{sec:exp_components}
\label{sec:exp_aas}

\revtwo{We ablate \textit{Approximation as Smoothing} and Sol-Exp on MiniMax~H3 ($107.0$\,ms dense BF16) for accuracy and speed.}

\vspace{2pt}
\begin{wraptable}[9]{r}{0.525\linewidth}
\vspace{-22pt}
\centering
\captionsetup{type=table,position=top,aboveskip=0pt,belowskip=6pt}
\caption{\revtwo{\textbf{Approximation as Smoothing ablation} at 90\% sparsity on 1$\times$ B300 (73.6K Attn\,ms, rel-L2, quality).}}
\label{tab:ablation}\label{tab:aas}
\vspace{5pt}
\colorlet{nvgreen}{nvgreen!72}
\scriptsize\setlength{\tabcolsep}{1.2pt}
\renewcommand{\arraystretch}{1.12}
\begin{revtwoblock}
\begin{tabular*}{\linewidth}{@{\hspace{2pt}\extracolsep{\fill}}lcccccc@{\hspace{2pt}}}
\toprule
\textbf{Key Sm.} & \textbf{Apx.} & \textbf{Attn} & \textbf{rel-L2}$\downarrow$ & \textbf{PSNR}$\uparrow$ & \textbf{LPIPS}$\downarrow$ & \textbf{Aud.}$\downarrow$ \\
\midrule
None & \xmarker & 8.2 & 0.206 & 22.24 & 0.210 & 0.068 \\
Per-blk. & \xmarker & 9.1 & 0.187 & 22.25 & 0.197 & 0.062 \\
None & \cmarker & 8.5 & 0.176 & 22.47 & 0.203 & 0.049 \\
Global & \cmarker & 9.9 & 0.174 & 22.66 & 0.195 & 0.045 \\
\hlrow
\textbf{Per-blk.} & \textbf{\cmarker} & \textbf{8.8} & \textbf{0.154} & \textbf{22.61} & \textbf{0.189} & \textbf{0.044} \\
\bottomrule
\end{tabular*}
\end{revtwoblock}
\end{wraptable}

\noindent\revtwo{\textbf{Approximation as Smoothing.}\hspace{1em}In Table~\ref{tab:ablation}, both branches of \textit{Approximation as Smoothing} are individually effective and complementary: relative to disabling both ($0.206$ rel-$\ell_2$), per-block smoothing alone lowers rel-$\ell_2$ to $0.187$, coarse approximation alone lowers it to $0.176$, and combining both cuts rel-$\ell_2$ by $25\%$ to $0.154$ ($22.61$\,dB PSNR). Removing key smoothing degrades LPIPS ($0.189\to0.203$), whereas removing block approximation degrades audio error ($0.044\to0.062$). Replacing per-block with global smoothing ($-\bar{\boldsymbol{K}}$) adds a $1.4$\,ms HBM pass ($+1.1$\,ms net, $8.8\to9.9$\,ms) while uniformly raising rel-$\ell_2$ ($0.174$) and LPIPS ($0.195$). Within our 80\%-sparse kernel, exact 4-bit attention takes $80.1\%$ of core time, leaving $19.9\%$ for smoothing ($6.7\%$), routing ($5.1\%$), and approximation ($8.1\%$).}

\vspace{6pt}
\noindent\begin{minipage}[b]{0.505\linewidth}
\captionsetup{type=table,position=top,aboveskip=0pt,belowskip=6pt}
\caption{\revtwo{\textbf{Sol-Exp backend ablation} at 90\% sparsity on 1$\times$ B300 (73.6K Attn\,ms, rel-L2, quality).}}
\label{tab:solexp}
\vspace{5pt}
\colorlet{nvgreen}{nvgreen!72}
\scriptsize\setlength{\tabcolsep}{1.2pt}
\renewcommand{\arraystretch}{1.38}
\begin{revtwoblock}
\begin{tabular*}{\linewidth}{@{\hspace{2pt}\extracolsep{\fill}}lccccc@{\hspace{2pt}}}
\toprule
\textbf{Softmax Backend} & \textbf{Attn} & \textbf{rel-L2}$\downarrow$ & \textbf{PSNR}$\uparrow$ & \textbf{LPIPS}$\downarrow$ & \textbf{Aud.}$\downarrow$ \\
\midrule
HW \texttt{ex2}+RTN (SFU) & 20.5 & 0.154 & 22.62 & 0.191 & 0.054 \\
Static E2M1 (no dyn.) & 8.6 & 0.206 & 20.55 & 0.261 & 0.091 \\
Sol-Exp $(2.0,7.0)$ & 8.8 & 0.163 & 22.22 & 0.198 & 0.058 \\
\hlrow
\textbf{Sol-Exp $(1.5,6.95)$} & \textbf{8.8} & \textbf{0.154} & \textbf{22.61} & \textbf{0.189} & \textbf{0.044} \\
\bottomrule
\end{tabular*}
\end{revtwoblock}
\end{minipage}\hfill
\begin{minipage}[b]{0.465\linewidth}
\begingroup
\definecolor{solGrid}{HTML}{D3D5D4}%
\definecolor{solDarkGreen}{HTML}{315F00}%
\definecolor{solNvGreen}{HTML}{76B900}%
\resizebox{\linewidth}{!}{%
\begin{tikzpicture}[x=1pt,y=1pt,line cap=round,line join=round,every node/.style={inner sep=0pt,outer sep=0pt}]
\path[use as bounding box] (0,0) rectangle (215,87);
\foreach \val/\yp in {0.122/28.24, 0.126/48.72, 0.130/69.20} {
    \draw[solGrid,densely dashed,line width=0.35pt] (32.0,\yp) -- (208.0,\yp);
    \node[font=\fontsize{6.4}{7.1}\selectfont,anchor=east,text=black!75] at (29.0,\yp) {\val};
}
\draw[black!75,line width=0.55pt] (32.0,83.5) -- (32.0,18.0) -- (208.0,18.0);
\node[font=\fontsize{6.5}{7.2}\selectfont,rotate=90,anchor=center,text=black!80] at (6.0,50.8) {\textbf{rel-L2}$\downarrow$};
\foreach \xp/\lbl in {50.0/1.25, 142.0/1.75, 188.0/2.00} {
    \draw[black!65,line width=0.45pt] (\xp,18.0) -- (\xp,16.2);
    \node[font=\fontsize{6.4}{7.1}\selectfont,anchor=north,text=black!80] at (\xp,14.5) {\lbl};
}
\draw[solDarkGreen,line width=0.65pt] (96.0,18.0) -- (96.0,15.9);
\node[font=\fontsize{6.6}{7.3}\selectfont\bfseries,anchor=north,text=solDarkGreen] at (96.0,14.5) {1.50};
\node[font=\fontsize{6.6}{7.3}\selectfont,anchor=south,text=black!82] at (120.0,0.6) {\textbf{Slope $\alpha$}};
\draw[solNvGreen,line width=1.65pt] (50.0,55.79) -- (96.0,29.62) -- (142.0,42.12) -- (188.0,70.43);
\path[fill=solNvGreen,draw=white,line width=0.45pt] (50.0,55.79) circle (2.55);
\path[fill=solNvGreen,draw=white,line width=0.45pt] (142.0,42.12) circle (2.55);
\path[fill=solNvGreen,draw=white,line width=0.45pt] (188.0,70.43) circle (2.55);
\path[fill=solDarkGreen,draw=white,line width=0.55pt] (96.0,29.62) circle (3.05);
\end{tikzpicture}%
}%
\endgroup
\captionsetup{type=figure,aboveskip=4pt,belowskip=0pt}

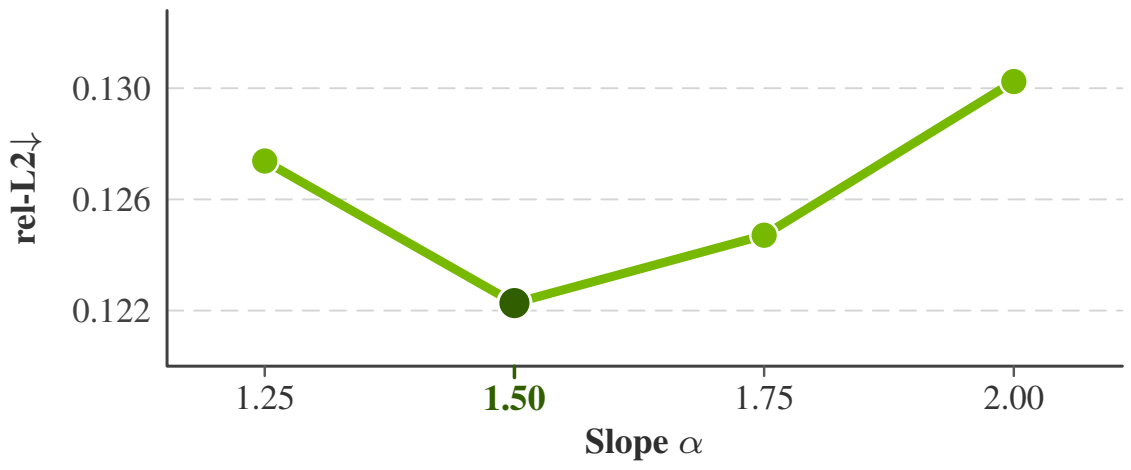
\captionof{figure}{\revtwo{\textbf{Sol-Exp slope sweep} (rel-L2$\downarrow$) over slope $\alpha$.}}
\label{fig:solexp_sweep}
\end{minipage}

\begin{revtwoblock}
\paragraph{Sol-Exp Accuracy and Efficiency.}
In Table~\ref{tab:solexp}, Sol-Exp cuts attention latency from $20.5$ to $8.8$\,ms ($2.33\times$ at $90\%$ sparsity; $2.66\times$ at $80\%$, $34.3\to12.9$\,ms) while matching hardware \texttt{ex2}+RTN in rel-$\ell_2$ ($0.154$) and PSNR ($22.61$ vs.\ $22.62$\,dB) with lower LPIPS and audio error. Removing dynamic per-group scaling (Fig.~\ref{fig:fp8_kernel}(c), static E2M1) runs in $8.6$\,ms but loses $2.06$\,dB PSNR ($20.55$\,dB) and doubles audio error to $0.091$.

\paragraph{Sensitivity to Mapping Coefficients.}
Reverting $(\alpha,c_0)$ from $(1.5,6.95)$ to $(2.0,7.0)$ at equal $8.8$\,ms latency raises rel-$\ell_2$ to $0.163$, drops PSNR by $0.39$\,dB ($22.22$\,dB), and raises audio error to $0.058$. Sweeping $\alpha{\in}\{1.25,1.5,1.75,2.0\}$ in Figure~\ref{fig:solexp_sweep} yields a smooth U-curve minimized at $\alpha{=}1.5$ (and similarly at $90\%$ sparsity), while $c_0{=}7.0$ closely overlaps $6.95$, confirming that softening the slope $\alpha$ across subnormal code~1 drives the gain.
\end{revtwoblock}

\section{Conclusion}
\label{sec:conclusion}

\begin{revtwoblock}
We presented \ourmethod{}, a training-free attention operator that unifies block sparsification and 4-bit quantization in a single online-softmax pass.
Through \textit{Approximation as Smoothing}, \ourmethod{} computes on-chip coarse scores once and reuses them for routing, tail approximation, and per-block key smoothing with zero extra HBM I/O.
Paired with Sol-Exp subnormal NVFP4 softmax, it eliminates both memory-traffic and SFU bottlenecks on Blackwell GPUs, delivering consistent speedups and quality across video-audio generation, 2K refinement, and 4K image editing.
\end{revtwoblock}

\clearpage
{
  \small
  \bibliographystyle{unsrtnat_urllast}
  \bibliography{ref}
}

\end{document}